\documentclass[11pt]{article}
\usepackage[margin=1in]{geometry}
\usepackage{amsmath,amssymb,amsthm,mathtools,booktabs,enumitem,array,xcolor,graphicx,multirow}
\usepackage[numbers,sort&compress]{natbib}
\usepackage{hyperref}
\usepackage{authblk}

\usepackage[capitalize,noabbrev]{cleveref}
\hypersetup{hidelinks}
\theoremstyle{plain}
\newtheorem{proposition}{Proposition}

\theoremstyle{definition}
\newtheorem{definition}{Definition}
\theoremstyle{remark}

\theoremstyle{definition}

\newcommand{\ttbar}{t\bar t}
\newcommand{\pt}{p_{\mathrm T}}
\newcommand{\effev}{\varepsilon_{\ttbar}}

\title{Incidence Transformers: Scalable Hypergraph Attention for Relational Reasoning}

\author[1]{Gage DeZoort}
\author[2]{Andre Frankenthal}
\author[1]{Boris Hanin}

\affil[1]{Department of Operations Research and Financial Engineering, Princeton University, Princeton, NJ 08544}
\affil[2]{Department of Physics and Astronomy, University of California at Irvine, Irvine, CA 92697}

\date{}

\begin{document}
\maketitle

\section*{Abstract}
Many scientific problems involve hierarchical relationships, but transformers learn relational information only implicitly. We introduce the incidence transformer, which models relationships of any order as hyperedge tokens, updated on equal footing with the entities they relate. Attention is coupled across token orders and masked to the structure of the input hypergraph. We derive CoupledP, a parameterization under which a single learning rate, tuned once on a small model, remains optimal for every loss term as models grow from 12 million to 177 million parameters. With no retuning, incidence transformers achieve a state-of-the-art full-event efficiency of $69.8\%$ on the HyPER benchmark for reconstructing all-hadronic $\ttbar$ decays, a combinatorial assignment problem at the Large Hadron Collider. Training on up to four times HyPER's data retains learning rate transfer, removes overfitting, and raises this efficiency to $70.0\%$.

\begin{figure*}[t]
  \centering
  \includegraphics[width=\textwidth]{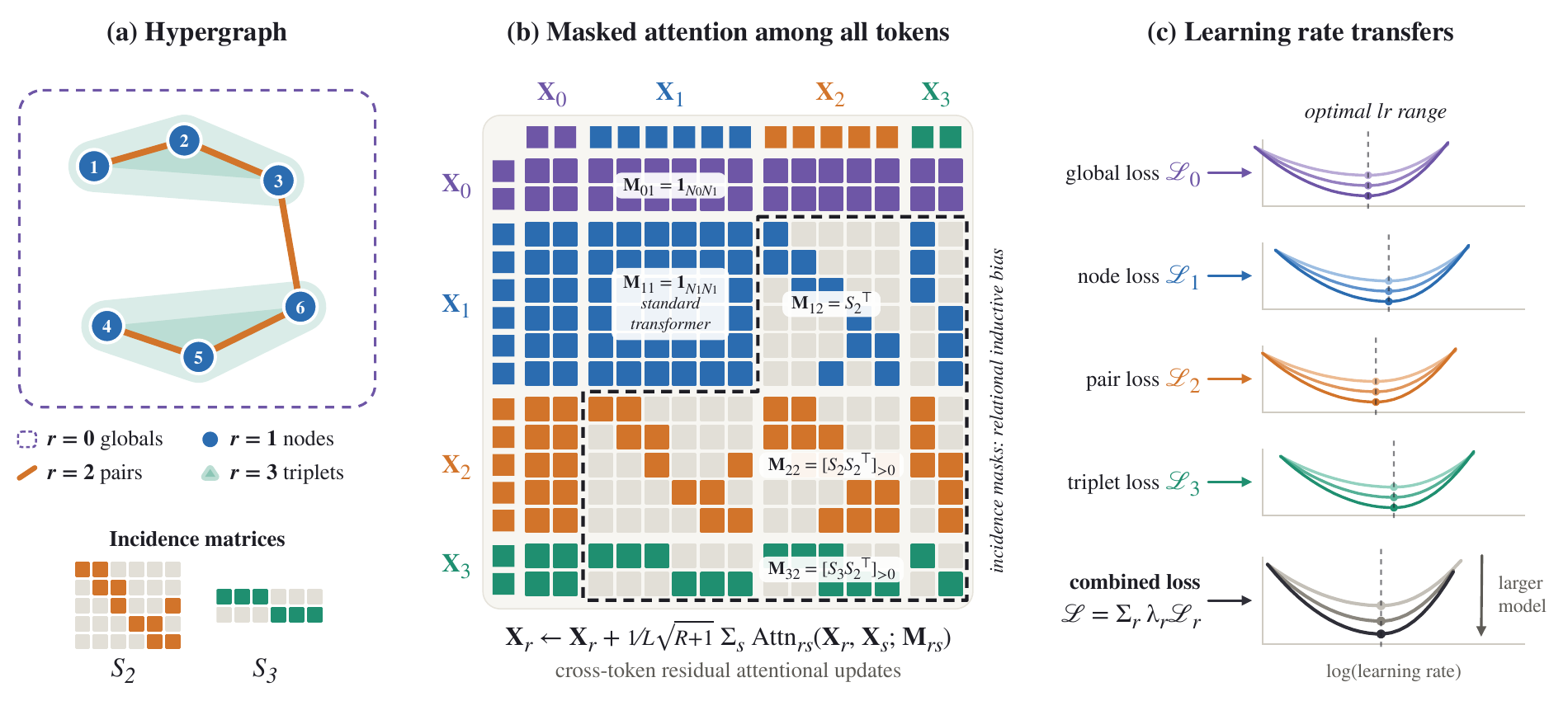}
  \caption{\textbf{Incidence transformer under CoupledP.}
  \textbf{(a)}~A hypergraph with $R=3$ is represented using incidence matrices $S_r$ that indicate node-hyperedge membership. 
  \textbf{(b)}~Attention is all-to-all for globals and nodes, but is masked (grey entries) when involving edges, enforcing a relational inductive bias. 
  \textbf{(c)}~Token orders receive separate readouts and losses $\mathcal L_r$, which are jointly optimized. Under CoupledP the optimal learning rate is nearly the same for every loss term, for the combined loss, and for every model size (see Fig.~\ref{fig:transfer}).}
  \label{fig:model}
\end{figure*}

\section{Introduction}
\label{sec:intro}

Transformers learn relations between tokens, but treat the relations themselves as second-class. 
However, the natural world is full of relationships that exist a priori. 
Atoms are connected by bonds and arranged into motifs like rings; particles decay in parent-child chains; social networks organize into overlapping groups and subgroups. 
Modeling known relationships explicitly has improved performance in many applications, from pair representation in AlphaFold~\citep{jumper2021alphafold2} to pairwise attention biases in jet tagging~\citep{qu2022part} and atomic message passing in interatomic potentials~\citep{batzner2022nequip}. 
Moreover, link prediction tasks like particle tracking at the Large Hadron Collider (LHC)~\citep{ju2021exatrkx,dezoort2021charged} and atomic contact prediction~\citep{dwivedi2022lrgb} require outputs at the level of relations themselves.
Our goal is to develop a principled transformer that reasons about relationships on equal footing with the entities they relate. 
To this end, we introduce the \textit{incidence transformer}, which attends jointly over entities and hyperedges describing their interactions at arbitrary order.

One of the most powerful strategies for increasing neural network performance is scaling, yet tuning hyperparameters at scale can be prohibitively expensive.
This has motivated a growing literature on \textit{hyperparameter transfer}, which seeks to parameterize models such that their optimal hyperparameter settings are roughly independent of scale~\citep{yang2021tensor,yang2023tensorprogramsivb,yang2024tensorvi,bordelon2024depthwise}.
Concretely, hyperparameter transfer is achieved through a neural network \textit{parameterization}, a set of initialization variances, forward multipliers, and learning rate scalings with respect to width ($D$) and depth ($L$) that leads to non-trivial feature learning at every scale.
Incidence transformers have multi-order inputs and readouts, with coupled attention between them, and per-order loss functions, and must therefore be carefully parameterized to achieve performance at scale. 
We provide a parameterization called \textit{CoupledP} under which a single learning rate, tuned on a 12.5M-parameter model, remains optimal for every loss term at 177M parameters.

Relational modeling is fundamental to discovery in particle physics.
In every proton-proton collision event at CERN's LHC, high-level physics objects reconstructed from low-level detector inputs (``hits'') must be assigned to the particles that produced them. 
All-hadronic decays of top-antitop quark pairs ($\ttbar$) are a particularly difficult signal to reconstruct because each top (antitop) in the pair decays to a bottom (antibottom) quark, observed as a $b$-jet, and a $W$ boson, which in turn decays to a quark-antiquark pair ($q\bar{q}'$). Each particle in the final state is observed as a jet. The decay chain can be summarized as:

\[
    t\bar{t}\rightarrow (bW^+)\,(\bar{b}W^-) \rightarrow (b\,(q_1\bar{q}_2))\;(\bar{b}\,(q_3\bar{q}_4)),
\]

which is only fully reconstructed when each $W$ boson has been assigned its correct jet pair, and when each top quark has been assigned its correct jet triplet.
This combinatorial assignment problem is complicated by the presence of imperfect $b$-tagging algorithms and additional jets not originating from the signal of interest.

We model the $\ttbar$ identification problem as a multi-objective learning task on hypergraphs with pair edges corresponding to $W$-boson decays and triplet edges corresponding to top (or antitop) decays, demonstrating state-of-the-art performance on the HyPER~\citep{birchsykes2024hyper} jet assignment benchmark with no retuning of the learning rate.

Our contributions are as follows:
\begin{itemize}
    \item The incidence transformer architecture (Sec.~\ref{sec:results-model}), based on \textbf{cross-attentional updates between global, node, and hyperedge tokens of any order}, with relational encoding enforced through node-hyperedge incidence matrices and line-graph edge attention masks.
    \item The CoupledP parameterization for \textbf{learning rate transfer across multiple loss objectives} in incidence transformers (Sec.~\ref{sec:coupledp}). A single learning rate is optimal for every loss term from 12.5M to 177M parameters (Fig.~\ref{fig:transfer}), supported by numerical stability probes (Fig.~\ref{fig:stability-probe}) and scaling arguments (Prop.~\ref{prop:informal-proxy-prop}).
    \item \textbf{State-of-the-art performance} on HyPER $\ttbar$ jet assignment with no retuning (Sec.~\ref{sec:exp-sota}), and empirical evidence that \textbf{overfitting is mitigated, and learning rate transfer is retained, as the training data is scaled} (Sec.~\ref{sec:exp-data-scaling}).
\end{itemize}

\section{Results}
\label{sec:results}

We begin by introducing multi-order relational data in Sec.~\ref{sec:input-data}, which serve as inputs to the incidence transformer introduced in Sec.~\ref{sec:results-model}. 
We then introduce CoupledP in Sec.~\ref{sec:coupledp}, validating it through scaling arguments summarized informally and empirical studies of numerical stability and learning rate transfer.  
Using the optimal learning rate identified in the transfer scan, we show that incidence transformers achieve state-of-the-art performance on the HyPER public $\ttbar$ dataset in Sec.~\ref{sec:exp-sota}. Finally, we generate more HyPER samples and explore performance scaling with respect to dataset size in Sec.~\ref{sec:exp-data-scaling}.

\subsection{Multi-order Relational Data}
\label{sec:input-data}

Inputs are represented by tokens of $R+1$ different orders, where the order $r$ of a token is the number of nodes it relates:
\begin{itemize}
    \item \textbf{Globals} ($r=0$): learned tokens that contain no nodes and describe the input as a whole, such as a collision event or a molecule.
    \item \textbf{Nodes} ($r=1$): entities, such as jets in an event or atoms in a molecule.
    \item \textbf{Pairs} ($r=2$): pairwise edges linking two nodes, such as a $W$ boson candidate formed from two jets or a molecular bond between two atoms. 
    \item \textbf{Triplets} ($r=3$): hyperedges linking three nodes, such as a top quark candidate formed from three jets or the angle spanned by three bonded atoms.
    \item \textbf{Higher orders} ($r\ge 4$): hyperedges linking $r$ nodes, such as a six-atom ring in a molecule.
\end{itemize}
Each order has $N_r$ tokens with input features $\mathbf X_r\in\mathbb{R}^{N_r\times d^\mathrm{in}_r}$, where $d^\mathrm{in}_r$ is the input dimension for token order $r$.
Node--hyperedge membership is indicated through incidence matrices
\begin{equation}
    S_r\in\{0,1\}^{N_r\times N_1},\qquad r\in\{2,\dots,R\},
    \label{eq:incidence}
\end{equation}
whose entry in row $a$ and column $b$ is 1 when node $b$ belongs to hyperedge $a$, and zero otherwise.
These incidence matrices are used to mask attention involving hyperedges, imparting a relational inductive bias (see Sec.~\ref{sec:results-model}).
Throughout we take $S_1 = \mathbf{I}_{N_1}$, so that $[S_1 S_s^{T}]_{>0} = S_s^{T}$ for $s \geq 2$: a node attends to the hyperedges that contain it. 
An example $R=3$ hypergraph, and its associated incidence matrices, are shown in panel (a) of Fig.~\ref{fig:model}. 

\subsection{Incidence transformers}
\label{sec:results-model}

The core operation of the incidence transformer is a residual update in which each token order $r$ attends to every token order $s$, including its own. 
Given queries $\mathbf Q_{r}^h$, keys $\mathbf K_{s}^h$, and values $\mathbf V_{s}^h$, the cross-order attentional update is
\begin{equation}
    \mathbf X_r
    \leftarrow
    \mathbf X_r
    +
    \frac{1}{L\sqrt{R+1}}
    \sum_{s=0}^{R}
    \mathrm{Attn}_{rs}\big(\mathbf X_r,\mathbf X_s\big),
    \qquad
    \mathrm{Attn}_{rs}\big(\mathbf X_r,\mathbf X_s\big)
    =
    \frac{1}{\sqrt D}\sum_{h=1}^{H}\mathbf A_{rs}^{h}\mathbf V_{s}^{h}\mathbf W_{O,rs}^{h},
    \label{eq:coupled-attention}
\end{equation}
where each pair of orders $(r,s)$ has its own weights.
The attention weights belonging to each head are masked according to the pair of token orders, 
\begin{equation}
\begin{aligned}
    \mathbf A_{rs}^{h}
    &=
    \operatorname{softmax}\!\Big(
        \tfrac{1}{d_h}\,\mathbf Q_{r}^{h}\big(\mathbf K_{s}^{h}\big)^{T}
        + \log \mathbf M_{rs}
    \Big),
    \\[4pt]
    \mathbf M_{rs}
    &=
    \begin{cases}
        \mathbf 1_{N_rN_s} & r=0 \text{ or } s=0 \text{ or } r=s=1,\\[2pt]
        \big[S_rS_s^{T}\big]_{>0} & \text{otherwise,}
    \end{cases}
\end{aligned}
    \label{eq:coupled-attention-mask}
\end{equation}
so that attention is all-to-all between globals and any other order, and all-to-all among nodes, but masked by the graph structure when involving higher-order tokens.
Restricted to the nodes ($r=s=1$), Eq.~\ref{eq:coupled-attention} is a standard transformer: every node attends to every other node, and no structure is assumed.
The graph enters only through the remaining masks.
A node attends to the hyperedges that contain it, a hyperedge attends to its member nodes, and two hyperedges attend to each other only if they share a node; in $t\bar t$ events, for example, a top candidate attends to the $W$ candidates it shares a jet with.
In this way, the incidence matrices $S_r$ impart a relational inductive bias at higher order, without constraining what the nodes can learn from each other (Fig.~\ref{fig:model}b).

\subsection{CoupledP}
\label{sec:coupledp}
CoupledP is a prescription for initialization, forward pass scalings, and learning rate scalings in incidence transformers trained via Adam (see Sec.~\ref{sec:methods-model}) that leads to learning rate transfer. 
It is developed to satisfy three desiderata: (i) \textit{Stable initialization}: hidden features are order one and outputs are at most order one at initialization;
(ii) \textit{Maximal updates}: after an optimizer step, the embedding and readout layers each move the features by order one, and each of the $L$ residual blocks by order $1/L$;
(iii) \textit{Complete feature learning}: no layer is lazy, meaning that no layer's features evolve as a linearization in any subset of the parameters~\citep{dey2025completep}. 

\begin{figure*}[ht!]
  \centering
  \includegraphics[width=\textwidth]{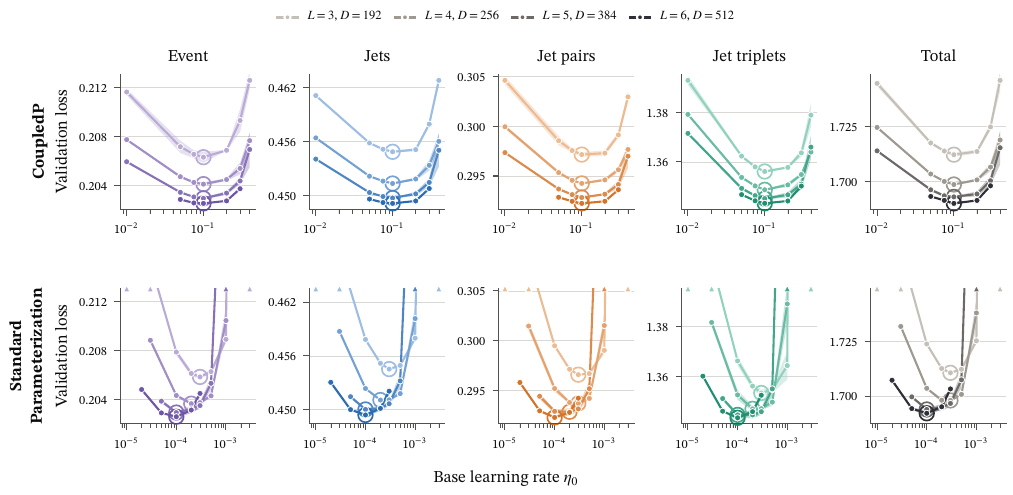}
  \caption{\textbf{The optimal learning rate transfers.} Validation loss at the end of training as a function of base learning rate $\eta_0$, for each loss term and for their weighted total (which includes an additional re-ranking loss), under CoupledP (top row) and the Standard Parameterization (bottom row; Supplementary Note~2.1), at sizes $(3, 192)$ (12.5M params), $(4, 256)$ (29.5M params), $(5, 384)$ (82.9M params), and $(6, 512)$ (177M params). 
  Training is via Adam for 50k steps with a warmup-flat-cosine schedule. Three seeds are averaged per point and error bands indicate their standard deviation. Rings mark each curve's minimum, and arrowheads mark points above the plotted range. CoupledP exhibits clear learning rate transfer across all loss terms, while the Standard Parameterization has drifting optima.}
  \label{fig:transfer}
\end{figure*}

CoupledP is summarized in Table~\ref{tab:coupledp}. 
It extends CompleteP~\citep{dey2025completep} in three key ways:

\begin{itemize}
\item \textbf{Multi-order inputs.} Tokens of different orders are assigned their own encoders, with support for learned global token embeddings. 
\item \textbf{Branch counting.} The attentional residual step sums over $R+1$ cross-token attention supports and is therefore normalized by $1/\sqrt{R+1}$, so that each stream's scale at initialization does not depend on the number of token orders.
\item \textbf{Multi-order readouts.} Each token order has its own readout and loss term, all with the same width parameterization. 
\end{itemize}

\begin{figure*}[ht!]
  \centering
  \includegraphics[width=0.9\textwidth]{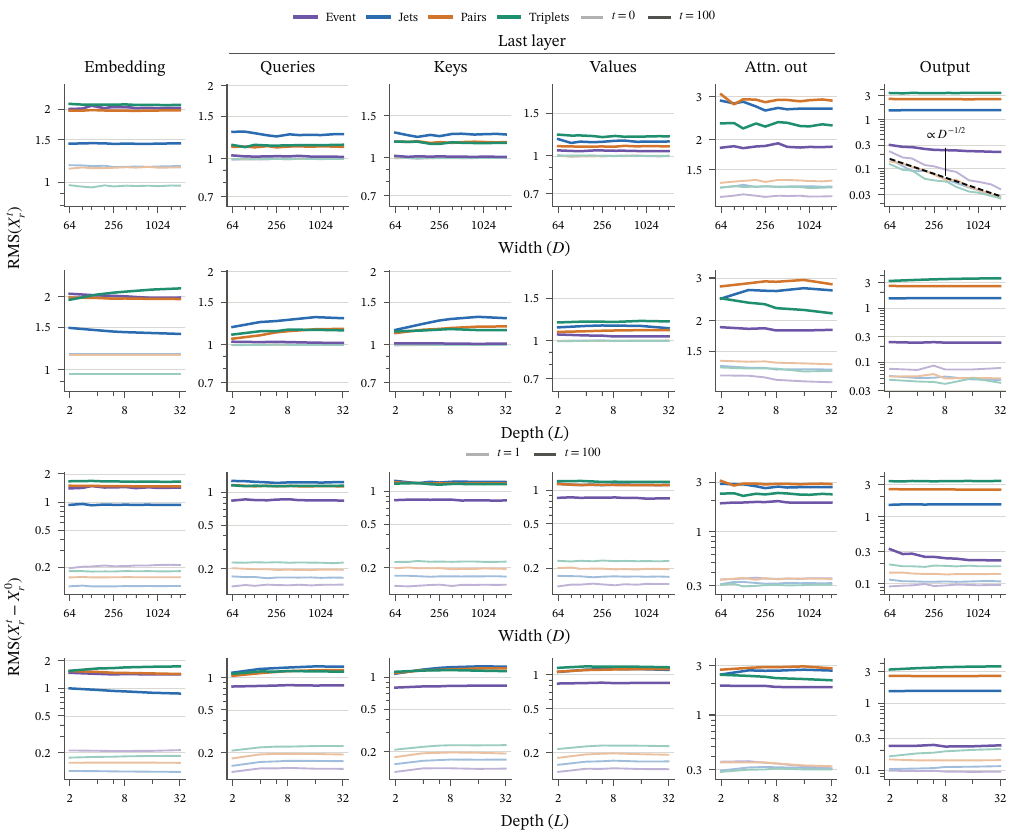}
  \caption{\textbf{Feature and update stability}. For each token order $r$ (color), we plot the coordinate-wise RMS of the features (top two rows) and their movements from init ($t=0$, bottom two rows) as functions of depth at fixed width $D=512$, and width at fixed $L=6$. 
  Each point is a mean over 10 seeds and 4 batches.
  Light and dark lines show early and late training: activations are displayed at init ($t=0$) and $t=100$ steps into training, and their movements are displayed after $t=1$ and $t=100$ steps. 
  CoupledP with learning rate $\eta_0=0.1$ (see Fig.~\ref{fig:transfer}) is used at every point.
  Under CoupledP, feature movement is approximately flat with respect to $D$ and $L$ in early training.
  Note that each readout (last column) scales like $D^{-1/2}$ at init, but is flat with respect to depth and width after one step of optimization. }
  \label{fig:stability-probe}
\end{figure*}

We validate CoupledP empirically in Figs.~\ref{fig:transfer} and~\ref{fig:stability-probe}, and theoretically through scaling analyses of a simplified incidence transformer, first with frozen attention (Def.~\ref{def:proxy} and Prop.~\ref{prop:proxy-prop}) and second with learned attention (Prop.~\ref{prop:attn-prop}).  
We combine Props.~\ref{prop:proxy-prop} and~\ref{prop:attn-prop} in the following informal statement:

\begin{proposition}[informal statement of Props.~\ref{prop:proxy-prop} and~\ref{prop:attn-prop}]
\label{prop:informal-proxy-prop}
Consider training the simplified incidence transformer of~\ref{sec:app-theory} of width $D$ and depth $L$ with Adam using an embedding learning rate $\eta^0=\eta_0\sigma$, residual branch learning rates $\eta^\ell=\eta_0/\sqrt{D}$ ($1\leq\ell\leq L$), and a readout learning rate $\eta^{L+1}=\eta_0\sigma$. 
Under CoupledP, (i) at initialization, every non-readout stream and branch output is order-one with respect to $D$ and $L$, and every readout stream scales like $D^{-1/2}$; (ii) after one optimizer step, every activation moves by at most order-one with respect to $D$ and $L$; (iii) the choice $\sigma=1/\sqrt{D}$ allows for the use of a global learning rate in any layer. 
\end{proposition}

The proofs of Props.~\ref{prop:proxy-prop} and~\ref{prop:attn-prop} are scaling arguments on a simplified incidence transformer after one step of optimization, assuming that intermediate features are aligned with their pooled means.
We show that the activations and their updates are stable with respect to scale, which are the basic requirements of feature learning in early training. 

Our empirical investigation validates CoupledP in realistic experimental settings involving, for example, long-horizon training, schedulers, and regularization.
Fig.~\ref{fig:transfer} tests learning rate transfer directly.
Under CoupledP, the validation loss is minimum when $\eta_0=0.1$ for every loss term and at every model size, from $12.5$M to $177$M parameters. 
Under the Standard Parameterization (see Supplementary Note~\ref{sec:sp-baseline}), the optimum drifts from $\eta_0 = 3\times 10^{-4}\ $ to $10^{-4}$ as model size increases; reusing the learning rate tuned at $(3,192)$ costs $0.003$ in validation loss at $(5,384)$ and $0.011$ at $(6,512)$.
Even with its learning rate retuned at every size, the Standard Parameterization underperforms at scale: its best validation loss is $0.0017$ below CoupledP's at $(3, 192)$ and $0.0021$ above it at $(6, 512)$.
Fig.~\ref{fig:stability-probe} shows why transfer holds: across a 32-fold range of widths and a 16-fold range of depth, activations and their movements after $1$ and $100$ steps are approximately flat, and the readouts, which scale as $D^{-1/2}$ at initialization, are order-one once training begins.

\begin{table}[t]
\caption{\textbf{CoupledP parameterization.}
Weights in each layer are initialized with the standard deviation shown and scaled with the corresponding multiplier. 
They are trained via Adam at the learning rate shown.
Rows marked $\star$ involve multi-order structure: embeddings and readouts are computed per token order $r$, and the factor $1/\sqrt{R+1}$ is introduced to rescale multi-order coupled attention.
The remaining rules follow from CompleteP~\citep{dey2025completep}.
The gauge parameter $\sigma$ does not change the training dynamics; $\sigma=1$ gives per-layer learning rates, and $\sigma=D^{-1/2}$ (used in all experiments) gives every parameter the learning rate $\eta_0/\sqrt D$.}
\label{tab:coupledp}
\begin{center}
\begin{small}
\renewcommand{\arraystretch}{1.15}
\setlength{\tabcolsep}{5pt}
\newcommand{\nostar}{\phantom{$\star$}}
\begin{tabular}{@{}>{\raggedright\arraybackslash\hangindent=1em}m{4.3cm} c c c >{\raggedright\arraybackslash}m{5.6cm}@{}}
\toprule
 & Init.\ std & Multiplier & Adam LR & Scaling behavior \\
\midrule
\multicolumn{5}{@{}l}{\textit{Weights}} \\
$\star$ Embedding & $\sigma$ & $1/(\sigma\sqrt{d^\mathrm{in}_r})$ & $\eta_0\sigma$ & Order-one activations and updates for every token order $r$, regardless of its input size \\ \addlinespace[3pt]
\nostar{} Hidden (attention, MLP) & $1$ & $1/\sqrt{\text{fan-in}}$ & $\eta_0/\sqrt D$ & Order-one activations and updates in every hidden layer \\ \addlinespace[3pt]
$\star$ Readout & $\sigma$ & $1/(\sigma D)$ & $\eta_0\sigma$ & Order-one output updates; each token order receives this scaling, in addition to its loss weight $\lambda_r$ \\
\midrule
\multicolumn{5}{@{}l}{\textit{Forward-pass scalings}} \\
\nostar{} Attention logits & -- & $1/d_h$ & -- & Order-one logits once queries and keys align ($d_h$ fixed, $H=D/d_h$) \\ \addlinespace[3pt]
$\star$ Attention residual, summed over $R+1$ orders & -- & $1/(L\sqrt{R+1})$ & -- & Order-one residual activations and order-$1/L$ updates when every order attends to every order \\ \addlinespace[3pt]
\nostar{} MLP residual & -- & $1/L$ & -- & Order-$1/L$ updates to residual activations \\ \addlinespace[3pt]
$\star$ Masked softmax over supports $\mathbf M_{rs}$ & -- & none & -- & Row-stochastic attention regardless of support size \\
\bottomrule
\end{tabular}
\end{small}
\end{center}
\end{table}

\subsection{State of the art on all-hadronic \texorpdfstring{$\ttbar$}{ttbar} jet assignment}
\label{sec:exp-sota}
All-hadronic $\ttbar$ reconstruction is a benchmark task for particle physics reconstruction algorithms: given a set of $N_1$ jets, how should they be grouped into pairs corresponding to $W$ bosons and triplets corresponding to top quarks? We apply incidence transformers to the task with four orders of tokens ($R = 3$), each with its own objective. Global tokens regress the top-antitop mass, jets are classified by role (unassigned, $b$, or light-flavor), pairs are classified as $W$ candidates, and triplets as top quark candidates. Input features and loss terms are enumerated in Methods (Sec.~\ref{sec:methods-hyper}).

We benchmark incidence transformers under CoupledP on HyPER, a public all-hadronic $\ttbar$ simulation from~\citet{hyper_dataset_zenodo} and~\citet{birchsykes2024hyper} containing 7.9M train events, 0.44M validation events, and 0.44M test events. 
Performance is assessed through the full-event efficiency $\effev$~\citep{birchsykes2024hyper}, which measures the fraction of fully matched events in which the full $\ttbar$ decay chain is correctly assigned. 
We report this efficiency inclusive over all jet multiplicities, and binned by jet multiplicity for six jets (6j), seven jets (7j), and eight or more jets ($\geq$8j). 
Full training details are available in Methods (Sec.~\ref{sec:methods}). 

Table~\ref{tab:sota} compares incidence transformers trained at the transferred learning rate ($\eta_0 = 0.1$) to other published results on $\ttbar$ jet assignment.
Our $(3,192)$ model reaches $\effev = 69.67\pm 0.04\%$, outperforming Pairton's $69.44\pm 0.03\%$ inclusively and in every multiplicity bin.
Performance increases with scale; our $(4,256)$ model has $\effev=69.76\pm 0.04\%$.
Both Pairton and our model refine initial predictions iteratively; Pairton decodes in three sequential evaluations, while ours re-ranks the $K=8$ best assignments of its first pass with eight further evaluations (see Sec.~\ref{sec:methods-hyper}). 
Without re-ranking, our models reach $69.31\pm 0.03\%$ at $(3,192)$ and $69.40\pm 0.07\%$ at $(4,256)$ on the HyPER test set. 
Pairton reports their one-shot performance on the HyPER validation set to be $68.8\%$, while our first pass reaches $69.13\pm 0.03\%$ for $(3,192)$ and $69.17\pm 0.02\%$ for $(4,256)$.

\begin{table}[ht!]
\caption{Test-set full-event $\ttbar$ reconstruction efficiency (\%), inclusive and binned by jet multiplicity. Results for SPANet~\cite{shmakov2022spanet}, Topograph~\cite{ehrke2023topograph} and HyPER are recorded from \citet{birchsykes2024hyper} and Pairton's are from \citet{hermansen2026pairton}. Our models are labeled by depth and width $(L, D)$ and trained at the same transferred $\eta_0=0.1$. They include the re-ranking pass described in Methods. Our uncertainties are the standard deviation over five seeds ($\leq 0.1$ in every multiplicity bin).}
\label{tab:sota}
\begin{center}
\begin{small}
\setlength{\tabcolsep}{4pt}
\newcommand{\err}[1]{_{\pm#1}}
\begin{tabular}{@{}lrllll@{}}
\toprule
Model & Params & $\effev$ & 6j & 7j & $\geq$8j \\
\midrule
SPANet    & 10.7M & 65.1 & 80.1 & 65.4 & 48.7 \\
Topograph & 6.5M  & 64.5 & 80.5 & 64.9 & 47.2 \\
HyPER     & 0.35M & 67.0 & 81.6 & 67.2 & 51.3 \\
Pairton   & 1.2M  & $69.44\err{.03}$ & 82.98 & 69.88 & 54.59 \\
\midrule
Ours $(3, 192)$ & 12.5M & ${69.67}\err{.04}$ & {83.20} & {70.10} & {54.84} \\
Ours $(4, 256)$ & 29.5M & $\textbf{69.76}\err{.04}$ & \textbf{83.28} & \textbf{70.15} & \textbf{54.98} \\
\bottomrule
\end{tabular}
\end{small}
\end{center}
\end{table}

\begin{figure*}[ht!]
  \centering
  \includegraphics[width=\textwidth]{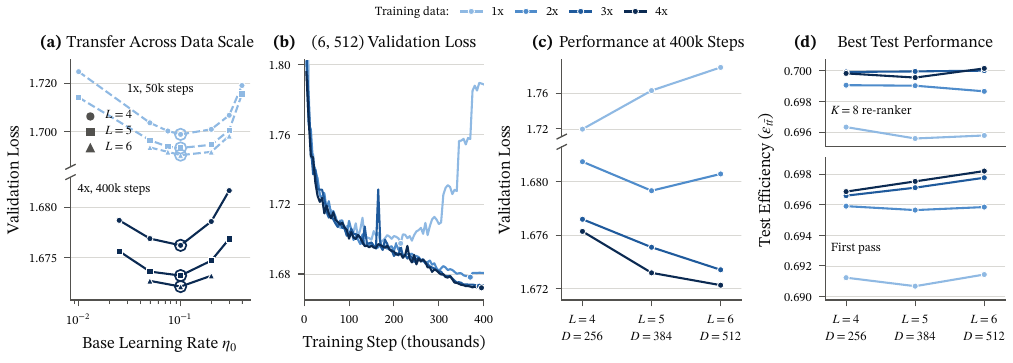}
  \caption{\textbf{Data scaling.} Models are trained at a fixed budget of 400k steps on $1\times$ to $4\times$ the HyPER training set, varying the number of unique events processed from 7.9M to 31.7M. \textbf{(a)} Learning rate transfer is observed not only across model scale, but also across training budget: $\eta_0 = 0.1$ is optimal for 50k train steps on HyPER's train set ($1\times$; dashed, mean of three seeds at the end of training) and for 400k steps on the $4\times$ configuration (solid, one seed, lowest validation loss of each run). Accordingly, subsequent panels fix $\eta_0 = 0.1$. \textbf{(b)} Validation loss during training for ($6,512$). Dots indicate the minimum validation loss of each run. \textbf{(c)} Validation loss after 400k steps at varying model size. \textbf{(d)} $\ttbar$ efficiency $\effev$ on the HyPER test set, from the checkpoint with the lowest validation loss, after the $K = 8$ re-ranker (top) and for the first pass alone (bottom).}
  \label{fig:data-scaling}
\end{figure*}

\subsection{Beyond HyPER: Data Scaling}
\label{sec:exp-data-scaling}

Neural scaling laws describe how performance improves when data grows together with model size~\citep{kaplan2020scaling,hoffmann2022chinchilla}. 
Outside the data scaling regime, large models are prone to overfitting. 
Collider benchmarks like HyPER are small relative to even moderate model size; for example, our incidence transformers have 3.7 parameters-per-event at $(4,256)$ ($29.5$M params) and 22 at $(6,512)$ ($177$M params). 
We explore training in an extended data regime by generating additional HyPER events following their published simulation chain (see~\citet{hyper_dataset_zenodo} and~\citet{birchsykes2024hyper}, and Supplementary Note~\ref{sec:extended-hyper}).
All models are evaluated on HyPER's test set.
We report the result of training models spanning 29.5M to 177M parameters across a ladder of increasing data scales that double, triple, and quadruple the size of the original HyPER train set, in Fig.~\ref{fig:data-scaling}. 
All models are trained for $400$k steps, so that at fixed train budget, the number of unique events processed is varied. 

Fig.~\ref{fig:data-scaling}(a) shows that the optimal learning rate $\eta_0 = 0.1$ transfers from a 50k step run over the HyPER train set ($1\times$) to a 400k step run over $4\times$ the data. Fixing $\eta_0 = 0.1$, we observe overfitting explicitly on HyPER alone ($1\times)$: the $(6, 512)$ model achieves its best validation performance near 200k steps (panel b), and validation loss at 400k steps increases with model size (panel c). At $2\times$, the largest model still trails the $(5, 384)$ model. Training with more data ($3\times$ or $4\times$) mitigates overfitting: validation loss decreases with model size, and the largest model's validation loss is still improving at the end of training. Panel (d) shows the consequences downstream, on the HyPER test set. Training on more data uniformly improves first pass predictions, from $69.1\%$ to $69.8\%$ at $(6, 512)$, and after re-ranking $\effev$ rises from $69.6\%$ at $1\times$ to $70.0\%$ at $3\times$ for every model size, with no further gain at $4\times$. At $4\times$, a single forward pass of the $(6, 512)$ model matches our re-ranked result on HyPER alone (Table~\ref{tab:sota}).

\section{Discussion}
\label{sec:discussion}

We have shown that incidence transformers parameterized under CoupledP exhibit learning rate transfer and robust performance at scale on a hypergraph learning task with multi-order objectives. 
As a consequence, a single configuration, tuned once at small scale, achieves state of the art on HyPER all-hadronic $\ttbar$ jet assignment. 
To explore the role of overfitting in HyPER, we generate additional events, and find that incidence transformers improve as the training set grows, at fixed training budget, with test efficiency saturating near $70\%$ from $3\times$ HyPER's train set. 
Our theoretical results analyze the first step of optimization via Adam, first for a proxy model with frozen attention, and then for a model with learned attention. 
They provide a concrete prescription for initialization and learning rate settings in each layer, leading to forward and backward pass stability and, downstream, learning rate transfer.
Our experiments demonstrate that these scaling arguments hold in long-horizon training with a warmup-flat-cosine learning rate schedule and regularization via dropout. 

Our results build on a broad literature of edge-aware models, from early variants like the Interaction Network~\citep{battaglia2016interactionnetworkslearningobjects} to modern graph transformers that attend over edges directly~\citep{hussain2022egt,kim2022tokengt,bergen2021edge,muller2024principled}, including ESA~\citep{buterez2025esa}, which uses edge attention masked to the corresponding line graph. 
Pair representations have been central to several recent models~\citep{jumper2021alphafold2,hussain2024tgt,ouyang2025pairmixer}, and hypergraph networks exchange messages between nodes and hyperedges~\citep{feng2019hgnn,chien2022allset}, but each maintains a single relational stream beyond the nodes. 
Hyperparameter transfer itself is well-characterized across width~\citep{yang2021tensor}, depth~\citep{yang2024tensorvi,bordelon2024depthwise}, attention heads~\citep{bordelon2024attention}, transformers~\citep{dey2025completep} and message passing GNNs~\citep{dezoort2026hpt}. 
Closest to our setting, \citet{multipath2026} study networks with parallel paths and predict how the optimal learning rate falls with depth; CoupledP instead holds the learning rate fixed across scale, normalizing the $R+1$ attention branches that update each token order. 
In jet assignment, a sequence of architectures has steadily improved reconstruction efficiency~\citep{shmakov2022spanet,shmakov2024spanetv2,ehrke2023topograph,birchsykes2024hyper,soybelman2025tiger,hermansen2026pairton}, typically reported at a single model size, while scaling behavior in particle physics has only recently begun to be measured~\citep{uslu2026scaling,birk2024aoj}.

We note several limitations of our present work.
Our results focus on $\ttbar$ in one decay channel, for simulated events. 
Our theoretical argument considers one optimizer step along the direct path to each readout, under a sign-update approximation of Adam, an alignment assumption on the features, and a fixed head width.
Finally, the number of triplet tokens grows with $N_1^3$, and the cost of attention among them as $N_1^6$, while re-ranking requires $K$ additional forward passes per event. 
In this sense, our approach is limited to events with tens of objects. 

With these limitations in mind, we anticipate many future applications and extensions of incidence transformers. 
A natural next step is multi-process reconstruction, in which one model assigns the decay products of many processes at once, trained on a much larger corpus. 
Applications in particle physics may include full-chain reconstruction, starting from tracks and calorimeter deposits, or even from individual hits themselves. 
More broadly, incidence transformers are applicable to any domain where structure exists a priori, for example molecules with bonds, angles, and higher order structures like rings, or knowledge graphs with different edge and node flavors.

\section{Methods}
\label{sec:methods}

Sec.~\ref{sec:methods-model} introduces the incidence transformer in full, parameterized under CoupledP for training via Adam. 
Sec.~\ref{sec:methods-hyper} then reviews the dataset, preprocessing, and multi-objective input/loss scheme used for the HyPER all-hadronic $\ttbar$ dataset.
Finally, Sec.~\ref{sec:methods-data-code} lists the datasets and repositories used in this analysis. 

\subsection{Incidence transformer under CoupledP}
\label{sec:methods-model}

The forward pass of the incidence transformer is a layer-wise recursion over layer index $\ell$. 
Embeddings ($\ell=0$) and readouts ($\ell=L+1$) are computed through linear layers for each token order, and hidden activations ($1\leq\ell\leq L)$ through successive residual attentional and MLP updates. 

\paragraph{Optimization.}
We consider CoupledP for optimization via Adam, which updates each parameter $\theta^\ell_t$ as
\begin{equation}
    \theta_{t+1}^{\ell} = \theta_t^\ell - \eta^\ell \frac{\hat{m}_t^\ell}{\sqrt{\hat{v}_t^\ell}+\epsilon},
\end{equation}
where $\hat{m}_t$ and $\hat{v}_t$ are the exponentially averaged first and second gradient moments, at each optimization step. 
We neglect $\epsilon$, which~\citet{dey2025completep} show can impact transfer, by setting it to $10^{-14}$ in our experiments. 
Following \citet{dezoort2026hpt}, we write the embedding and readout parameterizations with respect to a gauge parameter $\sigma$, which controls the effective learning rate required per-layer: 
\begin{equation}
    \eta^0 = \eta_0\sigma,
    \qquad
    \eta^{1\leq\ell\leq L} = \eta_0/\sqrt{D},
    \qquad
    \eta^{L+1} = \eta_0\sigma,
\end{equation}
as summarized in Table~\ref{tab:coupledp}. 

\paragraph{Embedding.}
Inputs to the network are token-specific features $\mathbf X_r\in\mathbb{R}^{N_r\times d^\mathrm{in}_r}$, where $r\in\{0,1,\dots,R\}$. Each token order receives its own embedding layer. Nodes and hyperedges are treated identically,
\begin{equation}
    \mathbf X_r^0 =
    \frac{1}{\sigma\sqrt{d^\mathrm{in}_r}}
    \mathbf X_r
    \mathbf W_r^0
    \qquad
    r\in\{1,\dots,R\}
    \label{eq:embedding}
\end{equation}
where $\mathbf W_r^0\in\mathbb{R}^{d^\mathrm{in}_r\times D}$ has entries initialized iid from $\mathcal{N}(0,\sigma^2)$.
Each of the $N_0$ global tokens has an additional learned embedding so that it is non-identical,
\begin{equation}
    \mathbf X_0^0 =
    \frac{1}{\sigma\sqrt{d^\mathrm{in}_0}}
    \mathbf X_0\mathbf W_0^0
    +
    \frac{1}{\sigma}\,
    \mathbf U_0
\end{equation}
where the entries of $\mathbf W_0^0\in\mathbb{R}^{d^\mathrm{in}_0\times D}$ and $\mathbf U_0\in\mathbb{R}^{N_0\times D}$ are learned embeddings initialized iid from $\mathcal{N}(0,\sigma^2)$; each row of $\mathbf U_0$ is the embedding of a global token.
The addition of a learned embedding is inspired by \citet{devlin2019bert}.
Note that including a learned embedding is equivalent to adding one-hot input features to the global tokens, and does not change the scaling arguments.

\paragraph{Residual stream.}
Following the transformer's general structure, two successive residual steps are applied per layer. The first is attentional,
\begin{equation}
    \tilde{\mathbf X}_r^{\ell+1}
    =
    \mathbf X_r^{\ell}
    +
    \frac{1}{\sqrt{R+1}\,L}\sum_{s=0}^R
    \mathrm{Attn}_{rs}^\ell
    \Big(
        \bar{\mathbf X}_r^\ell;
        \
        \bar{\mathbf{X}}_s^\ell
    \Big),
    \label{eq:residual-attn}
\end{equation}
where the bar indicates that its input matrix has been layer-normed (without learnable parameters) row-wise, and the second is a gated MLP block,
\begin{equation}
    \mathbf X_r^{\ell+1}
    =
    \tilde{\mathbf X}_r^{\ell+1}
    +
    \frac{1}{L}\,\mathrm{MLP}_r^\ell
    \Big(
        \bar{\tilde{\mathbf X}}_r^{\ell+1}
    \Big).
\end{equation}
In practice, $\text{MLP}^\ell_r$ is SwiGLU with a hidden width $4D$~\citep{shazeer2020glu}.

\paragraph{Attention supports.}
We consider \textit{masked attention} using support matrices $\mathbf M_{rs}\in\{0,1\}^{N_r\times N_s}$.
All-to-all attention is defined over the all-ones matrix $\mathbf{1}_{N_rN_s}$ whose shape is $N_r\times N_s$.
In our experiments we use all-to-all node-node attention with $\mathbf M_{11} = \mathbf{1}_{N_1N_1}$.
Similarly, we allow globals to attend all-to-all to every token order.
To enforce the relational inductive bias encoded in each $r$-edge, we use \textit{masked edge attention} restricted to the line graph $S_rS_s^T$ induced by its incidence matrix (see \citet{buterez2025esa}); that is, two edge-level tokens may attend to each other only when they share a node. 
With these choices, our attention support masks are
\begin{equation}
    \mathbf M_{rs} =
    \begin{cases}
        \mathbf 1_{N_rN_s} & r=0,\ s=0, \text{ or } r=s=1,\\
        \big[S_rS_s^{T}\big]_{>0} & \text{otherwise.}
    \end{cases}
    \label{eq:support-rule}
\end{equation}

\paragraph{Attention.}
Attention between target order $r$ and source order $s$ is computed as in~\citet{vaswani2017attention}.
Suppressing layer indices, a target $\bar{\mathbf X}_r:=\text{LN}(\mathbf X_r)$ attends to sources $\bar{\mathbf X}_s$ allowed by the support $\mathbf M_{rs}$.
Using the $\alpha_\mathcal{A}=1$ parameterization from~\citet{bordelon2024attention} and introducing a per-head superscript $h$, the queries, keys, and values are
\begin{equation}
\begin{gathered}
    \mathbf Q_{rs}^h =
    \tfrac{1}{\sqrt{D}}\,\bar{\mathbf X}_r\mathbf W_{Q,rs}^h,
    \qquad
    \mathbf K_{rs}^h =
    \tfrac{1}{\sqrt{D}}\,\bar{\mathbf X}_s\mathbf W_{K,rs}^h,
    \\[2pt]
    \mathbf V_{rs}^h =
    \tfrac{1}{\sqrt{D}}\,\bar{\mathbf X}_s\mathbf W_{V,rs}^h,
\end{gathered}
\end{equation}
where each weight matrix is $D\times d_h$ and has entries sampled iid from $\mathcal{N}(0,1)$.
Attention logits are masked pre-softmax to compute attention weights
\begin{equation}
    \mathbf A_{rs}^h
    :=
    \text{softmax}\bigg(
        \frac{\mathbf Q_{rs}^h (\mathbf K_{rs}^h)^T}{d_h}
        +
        \log\mathbf M_{rs}
    \bigg)
    \label{eq:attn-weights}
\end{equation}
where the softmax is applied row-wise, and the full attentional update is
\begin{equation}
    \text{Attn}_{rs}\big(
        \bar{\mathbf{X}}_r, \bar{\mathbf{X}}_s
    \big)
    =
    \frac{1}{\sqrt{D}}\sum_{h=1}^{H}
    \big(
        \mathbf A_{rs}^h\mathbf V_{rs}^h
    \big)
    \mathbf W_{O,rs}^h
\end{equation}
where $\mathbf W_{O,rs}^h\in\mathbb{R}^{d_h\times D}$ has entries sampled iid from $\mathcal{N}(0,1)$.
Note that per-head matrix multiplication, summed over each head, corresponds to summing $Hd_h$ terms, so $D$ is the correct fan-in normalization.
Every $\text{Attn}_{rs}$ has separate weights, and we treat $d_h$ as fixed, preferring to scale $H$ as a proxy for $D$.
Dynamical mean field theory (DMFT) analyses from~\citet{bordelon2024attention} analyze the scaling for attention logits $\mathbf Q \mathbf K^T/d_h^{\alpha_\mathcal{A}}$, where $d_h$ is the per-head width, showing that different learning limits arise for $\alpha_\mathcal{A}=1/2$ and $1$. 
Throughout we fix $\alpha_\mathcal{A}=1$ and analyze the $H\rightarrow\infty$ limit at fixed $d_h$. 

\paragraph{Readouts and losses.}
Each token order has its own linear readout map,
\begin{equation}
    \hat{\mathbf y}_r =
    \begin{cases}
        \dfrac{1}{\sigma D}\,\dfrac{1}{N_0}\mathbf 1_{N_0}^{T}\mathbf X_0^{L}\,\mathbf W_0^{L+1}, & r = 0,\\[8pt]
        \dfrac{1}{\sigma D}\,\mathbf X_r^{L}\,\mathbf W_r^{L+1}, & 1\le r\le R,
    \end{cases}
    \label{eq:model-readouts}
\end{equation}
where the $N_0$ global tokens, which must produce a single graph-level output, are mean-pooled. 
Each entry of $\mathbf W_r^{L+1}\in\mathbb{R}^{D\times d^\mathrm{out}_r}$ is initialized iid from $\mathcal{N}(0,\sigma^2)$.
The total loss is $\mathcal L=\sum_r\lambda_r\mathcal L_r$ with per-order loss weights $\lambda_r$.

\subsection{All-Hadronic Top-Antitop Reconstruction in HyPER}
\label{sec:methods-hyper}

Jets in each HyPER collision event are labeled to reflect their assignments: $0$ for unassigned jets, $1$ for one top's $b$ quark, $2$ and $3$ for the same top's $W$ decay jets, and $4$, $5$, and $6$ likewise for the other top (see Sec.~\ref{sec:methods-data-code}).
Events themselves are represented as hypergraphs with four token orders ($R=3$), each with its own inputs, targets and loss term.
Note that every input feature is standardized with constants computed from HyPER's training set. 
 
\paragraph{Globals.} Event-level features are embedded as $N_0$ global tokens ($N_0=8$ by default) with identical input features 
\[
    \mathbf X_{0;k}=[\,n_{\text{jet}},\ n_{b},\ \log H_T,\ \log m_{\text{all}}\,],
\]
where $n_{\text{jet}}$ is the number of jets in the event, $n_b$ the number of $b$-tagged jets, $H_T$ the scalar sum of the jet $\pt$, and $m_{\text{all}}$ the invariant mass of the jets.
To disambiguate the global tokens, a learned embedding $u_k\in\mathbb R^D$ is added to each $\mathbf X_{0;k}$, so that each token starts from a distinct learned state.
Event-level outputs $\hat{y}_0$ are mean-pooled across the $N_0$ global tokens in layer $L+1$, and regress $\log m_{\ttbar}$, the generator-level log mass of the $\ttbar$ system, standardized across the training set, with an MSE loss $\mathcal{L}_0$.

\paragraph{Jets.} Jets are assigned features
\[
    \mathbf X_{1;u}=[\log E_u,\ \log p_{T,u},\ \eta_u,\ \cos\phi_u,\ \sin\phi_u,\ b_u,\ \log m_u]
\]
where $E_u$ and $p_{T,u}$ are energy and transverse momentum in GeV, $\eta$ and $\phi$ are angular coordinates, $b_u\in\{0,1\}$ is a $b$-tag, and $m_u$ is the jet mass.
These features, save for $m_u$, match those from ~\cite{hermansen2026pairton}. 
Jet-level outputs $\hat{\mathbf y}_1$ predict each jet's role, $\{\text{unassigned},\ b,\ \text{light}\}$, with a cross-entropy term $\mathcal{L}_1$.

\paragraph{Pairs.} Each jet pair $\{u,v\}$ is a 2-edge.
With a maximum of 20 jets per event, this yields at most 190 pairs.
A pair $w$, corresponding to an edge $\{u,v\}$ with $u<v$ in a $\pt$-sorted jet list, has features
\[\begin{aligned}
    \mathbf X_{2;w}=\big[\,&\mathbf X_{1;u}\,\|\,\mathbf X_{1;v}\,\|\,\Delta R_{uv},\ \Delta\eta_{uv},\ \Delta\phi_{uv},\ \log m_{uv},\\ &\log\pt^{\,uv},\ \log k_{T}^{\,uv},\ \log z_{uv},\ |\log(m_{uv}/m_W)|\,\big]
    \end{aligned}\]
where $m_{uv}$ and $\pt^{uv}$ are calculated from the pair's summed four vector, $k_T^{\,uv}=\min(p_{T,u},p_{T,v})\,\Delta R_{uv}$, $z_{uv}=\min(p_{T,u},p_{T,v})/(p_{T,u}+p_{T,v})$, and $m_W=80.4$~GeV.
Pair-level outputs $\hat{\textbf y}_2$ predict each pair's identity, $\{W \text{ pair},\ \text{same-top } b\text{--light pair},\ \text{other}\}$, with a cross-entropy term $\mathcal{L}_2$ over the candidate pairs.

\paragraph{Triplets.} Triplets of jets $\{u,v,w\}$ form 3-edges. With a maximum of 20 jets per event, this yields at most 1140 triplets. A triplet $c$, corresponding to edge $\{u,v,w\}$, has features
\[
\begin{aligned}
    \mathbf X_{3;c}=[\,&\bar{\mathbf X}_{uvw}\,\|\,\log m_{uvw},\ \log\pt^{\,uvw},\ \min\Delta R,\ \max\Delta R,\\
    &|\log(m_{uvw}/m_t)|,\ \min|\log(m_{jj}/m_W)|,\\
    &\log m_{(1)},\ \log m_{(2)},\ \log m_{(3)}\,]
\end{aligned}
\]
with $\bar{\mathbf X}_{uvw}$ the member mean, the minima and maxima taken over the triplet's three pairs, $m_{(1)}\le m_{(2)}\le m_{(3)}$ the masses of those pairs, and $m_t=172.5$~GeV. 
Each triplet $c$ receives a linear readout score $s_c:=\hat{y}_{3;c}$ via Eq.~\ref{eq:model-readouts}. 
In fully matched events (both tops labeled), the triplet term is the negative log-probability of the true triplet pair ($a^\star, b^\star$) among the set of all disjoint pairs, 
\[
    \mathcal{L}_\mathrm{triplet}
    =-\log\frac{\exp\!\big(s_{a^\star}+s_{b^\star}+g_{a^\star b^\star}\big)}
    {\sum_{(a,b)}\exp\!\big(s_a+s_b+g_{ab}\big)}.
\]
where $g_{ab}$ is a learned interaction 
\[
    g_{ab}=\frac{1}{2D}\Big(\langle q(\mathbf X_{3;a}^L),k(\mathbf X_{3;b}^L)\rangle+\langle q(\mathbf X_{3;b}^L),k(\mathbf X_{3;a}^L)\rangle\Big),
\]
where $q(\mathbf X)=\mathbf X\mathbf W_q/\sqrt{D}$ and $k(\mathbf X)=\mathbf X\mathbf W_k/\sqrt{D}$ are linear maps whose weights $\mathbf W_q, \mathbf W_k \in \mathbb{R}^{D\times D}$ are initialized iid from $\mathcal{N}(0,1)$, and $g_{ab}=0$ unless $a$ and $b$ are disjoint. 
In events with one labeled top $c^\star$, this triplet loss is $-\log\big(e^{s_{c^\star}}/\sum_c e^{s_c}\big)$, a softmax over the event's triplets.
Within each true top, a cross-entropy over the $W$-pair logits of its three pairs identifies the $W$ ($\mathcal{L}_W$).
The total triplet loss is $\mathcal{L}_3 = \mathcal{L}_\mathrm{triplet} + \mathcal{L}_\mathrm{W}$.

The total loss is $\mathcal L=\sum_r\lambda_r\mathcal L_r$ with $\lambda_r=1/H_r$, where $H_r$ is the loss of the best input-independent prediction for term $r$, measured on the HyPER training set. Empirically, we use $\lambda_0={1.00}$, $\lambda_1={0.954}$, $\lambda_2={1.50}$ and $\lambda_3={0.210}$. The order-0 loss has two parts: the regression of $\log m_{\ttbar}$, with weight $\lambda_0=1.00$, and the re-ranking loss with weight $\lambda_\mathrm{rr}=1/\ln 8=0.481$.

\paragraph{Attention supports for $\ttbar$.}
\label{app:ttbar-supports}
With $R = 3$, Eq.~\ref{eq:coupled-attention-mask} gives all-to-all attention to and from globals and among jets. Jets attend to the pairs and triplets that contain them ($\mathbf{M}_{12} = S_2^{T}$, $\mathbf{M}_{13} = S_3^{T}$), pairs and triplets attend to their member jets ($\mathbf{M}_{21} = S_2$, $\mathbf{M}_{31} = S_3$), and pairs and triplets attend to themselves and each other only when they share a jet ($\mathbf{M}_{rs} = [S_r S_s^{T}]_{>0}$ for $r, s \in \{2, 3\}$).

\paragraph{Re-ranking.}

Inspired by the iterative reconstruction of~\citet{hermansen2026pairton}, we refine first-choice jet assignments by feeding hypothesized decays back into the model, after an initial forward pass. 
The model's first pass scores the top and $W$ candidates separately, and a second pass scores complete assignments.
Following the first pass, each triplet $c$ with $W$ choice $k$ receives a decode score
\[
    S(c,k)=\log\operatorname{softmax}(\mathbf s)_c+\log\operatorname{softmax}(\boldsymbol \omega_c)_k,
\]
where $\mathbf s$ are the triplet scores and $\boldsymbol \omega_c$ are the logits of the three jet pairs belonging to each triplet (serving as $W$ pairs consistent with the top). 
Given a pair of disjoint triplets $\pi=(a,b)$, each with corresponding $W$ choices $(k_a,k_b)$, its first-pass score is $S(a,b,k_a,k_b) =S(a,k_a) + S(b,k_b) + g_{ab}$.
This serves as a ranking score, through which gradients do not flow; the $K$ ($K=8$ by default) highest-scoring hypotheses, denoted by a set $\Pi$, are retained as a shortlist of candidates. 

Hypotheses are fed back to the model as one-hot features indicating for jets whether they are a hypothesized $b$ jet or $W$ decay jet, for pairs whether they are a hypothesized $W$ or $b$--light same-top pair, and for triplets whether they are a hypothesized top. 
Globals receive nine additional hypothesis features: the log masses of the two hypothesized top quarks and of the two hypothesized $W$ bosons (each pair sorted), the difference of the two top log masses, the log mass and log $\pt$ of the hypothesized $\ttbar$ system, and the numbers of $b$-tagged jets among the two $b$ candidates and among the four $W$-decay jets.
Each set of hypothesis features is embedded following Table~\ref{tab:coupledp} and added to its corresponding embedding. 

The model is re-run once per hypothesis, with the same weights used in its first pass. 
An additional global-level output head, following the readout scalings in Table~\ref{tab:coupledp}, is used to produce a re-ranking score $r(\pi)$ from the mean-pooled global tokens. 
Re-ranking scores are trained via cross entropy over the shortlist, using the true assignment $\pi^\star$ as a target, 
\[
    \mathcal L_\mathrm{rr}=-\log\frac{\exp r(\pi^\star)}{\sum_{\pi\in\Pi}\exp r(\pi)},
\]
evaluated on fully matched events whose true assignment $\pi^\star$ is in the shortlist; other events contribute nothing.
It enters the total loss with weight $\lambda_\mathrm{rr}=1/\ln 8=0.481$, and both passes are trained together from initialization.
The predicted assignment is
\[
    \hat\pi=\operatorname*{arg\,max}_{\pi\in\Pi}\big[\,r(\pi)+\mu\,S(\pi)\,\big],
\]
with $\mu\in\{0,\,0.5,\,1,\,2\}$ chosen on the fully matched validation events with an even index.
Inference therefore costs $K+1=9$ forward passes per event.

\paragraph{Training and evaluation.}
All models are trained with Adam with $\epsilon = 10^{-14}$, with no weight decay or gradient clipping, in bf16 mixed precision with fp32 readouts. 
Events are grouped by jet multiplicity into eight bins: 6, 7, 8, 9, 10, 11--12, 13--14, and 15--20 jets. 
They are padded with masked slots to the maximum jet count in the bin. 
Batches of size 256 are drawn from one bin at a time; using static shapes reduces the cost of the forward pass. 
The learning rate has a warmup--flat--cosine schedule. 
In all training runs, the linear warmup takes $1$k steps, the flat phase lasts to half of the training budget, and the cosine phase decays the learning rate to zero over the second half of the training budget. 
The transfer scans in Fig.~\ref{fig:transfer} are trained for $50$k steps, the state-of-the-art runs in Table~\ref{tab:sota} for $200k$ steps, and the data scaling runs in Fig.~\ref{fig:data-scaling} for $400$k steps.
We train on all training events, including partially matched ones, validating every 5k steps and reporting test results from the checkpoint with the lowest validation loss.
Dropout with rate $0.2$ is applied to the attention weights of the node--node, pair--pair and triplet--triplet blocks, and of the blocks in which globals attend to nodes, pairs and triplets. 
The head dimension is fixed at $d_h = 32$ at every width, and layer normalization is used with no learnable parameters. 
The stability probe (Fig.~\ref{fig:stability-probe}) trains each model for 100 steps with batches of 8 events in fp32, measuring features on four fixed validation batches of events with 7, 8, 9 and 10 jets.

\subsection{Code and data availability}
\label{sec:methods-data-code}

Our code is available upon request. The HyPER dataset is public~\cite{hyper_dataset_zenodo}; the additional samples used in Sec.~\ref{sec:exp-data-scaling} will be released with a future version of this work.

\paragraph{HyPER benchmark.}
HyPER's public simulated dataset~\cite{hyper_dataset_zenodo,birchsykes2024hyper} contains $\ttbar$ events at 13\,TeV generated with \textsc{MadGraph5\_aMC@NLO} (v2.9.16)~\cite{alwall2014madgraph} at next-to-leading order (NLO) in QCD, using the NNPDF3.0nlo parton distribution functions~\cite{ball2015pdfs} in the five-flavour scheme through LHAPDF6~\cite{buckley2015lhapdf6}.
Events are showered with \textsc{Pythia}8 (v8.306)~\cite{sjostrand2015pythia} and detector responses are simulated using \textsc{Delphes}~3.5.0~\cite{defavereau2014delphes} using the ATLAS detector geometry. 
Jets are built via the anti-$k_t$ algorithm~\cite{cacciari2008antikt} with cone radius $0.4$ and are required to have $\pt>25$\,GeV.
Supervised training labels are generated by matching jets to hard partons when the angular distance between them satisfies $\Delta R<0.4$. 
Only the closest jet to each parton is associated to it. 
The $b$-jets are tagged as in~\cite{ATL-PHYS-PUB-2015-022}. 
Jets are equipped with $\pt$, $\eta$, $\phi$, $E$, a binary $b$-tag, and a truth match label ($0=$ unmatched; $1=b$; $2,3=$ $W$ quarks of one top; $4=b$; $5,6=$ $W$ quarks of the other).
Realistic pre-selections are applied, including requirements that the event have $\geq 6$ jets, of which $\geq 2$ are $b$-tagged. 
Events are also required to contain at least one $W$ boson whose decay products have all been matched to it via $\Delta R<0.4$. 
Preselections yield $7{,}921{,}299$ train events, $439{,}692$ validation events, and $440{,}069$ testing events. 
The \textit{fully matched} subset, in which all
six decay quarks are matched to distinct jets, contains $2{,}116{,}231$ / $117{,}487$ / $116{,}960$
of them; the remaining \textit{partially matched} events have at least one decay quark without a
matched jet. The full jet multiplicity is kept, up to 20 jets per event.

\section*{Acknowledgments}
BH is supported by a 2024 Sloan Fellowship in Mathematics, NSF CAREER grant DMS-2143754, and NSF grant DMS-2133806, and DARPA AIQ grant (HR001124S0029). AF is funded by the DOE Office of Science.

\bibliographystyle{unsrtnat}
\bibliography{references}

\clearpage
\appendix
\renewcommand{\thesection}{Supplementary Note \arabic{section}}
\renewcommand{\thesubsection}{\arabic{section}.\arabic{subsection}}

\section{Theory}
\label{sec:app-theory}

\subsection{Desiderata for Transfer}
Following \citet{dey2025completep}, for every
token order $r$, every layer $\ell$, and uniformly in $D$ and $L$, a learning rate transfer parameterization should satisfy: 
\begin{enumerate}
  \item \textbf{Stable initialization.} Each stream has order-one entries, $X_{r;u,i}^\ell = \Theta(1)$, and each readout is bounded, $\hat{y}_r = O(1)$. 
  \item \textbf{Maximal updates.} One optimizer step moves each stream by $\Theta(1)$ in total, with every residual branch contributing $\Theta(1/L)$, and every coupled attentional update from $s \to r$ comprising an equal share of its block's contribution.
  \item \textbf{Complete feature learning.} No weight is lazy: the features computed by every block, and by every branch $(r,s)$ within it, change at leading order, not only their linearization.
\end{enumerate}
We do not re-derive the third property here; as in~\citet{dey2025completep}, it motivates the $1/L$ residual multiplier. 
In practice, at initialization outputs scale as $\hat{y}_r\sim D^{-1/2}$, but receive order-one updates, and are therefore stable once optimization begins (see Prop.~\ref{prop:proxy-prop} and Fig.~\ref{fig:stability-probe}). 

\subsection{Frozen-Attention Proxy}

Consider a simplified incidence transformer in which attention updates are replaced by fixed linear operators, the nonlinearity is identity, and the MLP branches are turned off. 
The purpose of investigating this proxy model is to expose how hyperparameter transfer principles generalize to coupled residual updates. 

\begin{definition}[Frozen-attention proxy]\label{def:proxy}
Fix token orders $r\in\{0,...,R\}$ with counts $N_r$, input dimensions $d^\mathrm{in}_r$, input features $\mathbf X_r\in\mathbb{R}^{N_r\times d^\mathrm{in}_r}$ with rows $\ell_2$-normed to $\sqrt{d^\mathrm{in}_r}$, incidence matrices $\mathbf S_r\in\{0,1\}^{N_r\times N_1}$, and attention supports $\mathbf M_{rs}\in\{0,1\}^{N_r\times N_s}$. A \textit{frozen-attention proxy} of depth $L$ and width $D$ is defined by:

\begin{enumerate}
\item[(P0)] \textit{Frozen message passing operators} for each pair of token orders $(r,s)$, defined as row-stochastic matrices $\mathbf T_{rs}\in\mathbb R^{N_r\times N_s}$ supported on $\mathbf M_{rs}$. 
\item[(P1)] \textit{Embedding} layers $\mathbf{X}_r^{0}=\frac{1}{\sigma\sqrt{d^\mathrm{in}_r}}\mathbf X_r\mathbf W_r^{0}$ where the entries of $\mathbf W^{0}_{r}$ are sampled iid from $\mathcal N(0,\sigma^2)$. Note that this form covers the case of learned global tokens $\mathbf{u}_k\in\mathbb{R}^{D}$, which can be viewed as embeddings of one-hot input features.  
\item[(P2)] \textit{Residual steps} summing over every coupling order,
\begin{align}
    \mathbf{X}^{\ell+1}_r = \mathbf{X}^{\ell}_r + 
    \frac{1}{L\sqrt{(R+1)D}}
    \sum_{s=0}^R \mathbf T_{rs}\mathbf X_s^{\ell}\mathbf W_{rs}^{\ell+1}
\end{align}
where the entries of $\mathbf W^{\ell+1}_{rs}$ are sampled iid from $\mathcal{N}(0,1)$. 
\item[(P3)] \textit{Readouts} computed separately for each token order as $\hat{\mathbf{y}}_r = \frac{1}{\sigma D}\mathbf{X}^L_r \mathbf{W}^{L+1}_r$ where the entries of $\mathbf{W}^{L+1}_r$ are sampled iid from $\mathcal{N}(0,\sigma^2)$.
\item[(P4)] \textit{Losses} computed separately for each token order as $\mathcal L_r(\hat{\mathbf{y}}_r, \mathbf{y}_r)$ and pooled as $\mathcal {L} = \sum_{r=0}^R \lambda_r\mathcal L_r$, where $\lambda_r$ are loss weights.
\end{enumerate}
Owing to our choice of initialization variances, forward pass scaling factors, and row-stochastic message passing operators, each embedding and post-residual stream activation is order-one with respect to $D$ and $L$ at initialization. 
As usual for $\mu$P-like scaling, readouts shrink with width. 
\end{definition}

\begin{proposition}[Feature learning across coupled streams]\label{prop:proxy-prop}
When training the frozen-attention proxy in Def.~\ref{def:proxy} via Adam, activations in the embedding and readout layers receive order-one updates, and each residual step receives an update of order $1/L$, when the embedding layer learning rate is $\eta^0 = \eta_0\sigma$, the residual stream learning rates are $\eta^\ell=\eta_0/\sqrt{D}$ for $1\leq\ell\leq L$, and the readout learning rate is $\eta^{L+1}=\eta_0\sigma$. 
\end{proposition}
\begin{proof}
    For concreteness, assume we are regressing a single target for each token order via MSE. 
    Note that this requires a pooling step per-token order, which we take to be a simple mean pool. 
    Each token order $t$ contributes a loss $\mathcal L_t = \frac{1}{2}(\hat{y}_t-y_t)^2$ to the total loss $\mathcal L = \sum_{t=0}^R \lambda_t\mathcal{L}_t$. 
    The gradients with respect to the weight matrices in each layer are therefore
    \begin{align}
        g^{\ell}_{\cdot;ij}
        :=
        \frac{\partial\mathcal L}
             {\partial W_{\cdot;ij}^{\ell}}
        =
        \sum_{t=0}^R
        \lambda_t\Delta_t
        \frac{\partial \hat{y}_t}
        {\partial W_{\cdot;ij}^{\ell}}
        \qquad\text{with}\qquad
        \Delta_t:=\hat{y}_t-y_t,
        \label{eq:proxy-prop-gradient-form}
    \end{align}
    where $\cdot$ is either a single token index in the first and last layers, or a pair of token indices in the residual layers. 
    In turn, the derivatives of each readout share a common form
    \begin{align}
        \frac{\partial \hat{y}_t}
         {\partial W_{\cdot;ij}^{\ell}}
        =
        \frac{1}{\sigma D}
        \frac{1}{N_t}
        \sum_{u=1}^{N_t}
        \frac{\partial\mathbf X_{t;u}^{L}}
             {\partial W_{\cdot;ij}^{\ell}}
        \cdot
        \mathbf w_t^{L+1},
        \label{eq:proxy-prop-loss-derivative-form}
    \end{align}
    where the token index is pooled.
    As a scaling approximation for Adam, we ignore moment averaging and set $\epsilon=0$, so that the movement of each weight under one Adam step is
    \begin{align}
        \delta W_{\cdot;ij}^\ell 
        \approx
        -\eta^\ell\frac{g_{\cdot;ij}^\ell}{|g_{\cdot;ij}^\ell|}
        =
        -\eta^\ell \text{sign}(g_{\cdot;ij}^\ell).
        \label{eq:proxy-prop-adam-sign-approx}
    \end{align}

    \paragraph{Embeddings.}
    Embedding features move as a result of weight updates $\delta W_{r;ij}^0$ induced by each optimizer step. 
    Many terms contribute to this movement, one directly, and many more through couplings in the residual stream; note that the latter contributions may contribute $L$ copies of $1/L$ contributions, but owing to the independence of weights in each layer, these contributions sum incoherently and are therefore subleading. 
    The direct contribution flows through the skip connections,
    \begin{equation}
        \frac{\partial\mathbf X_{t;u}^L}
             {\partial W_{r;ij}^{0}}
        \bigg|_{\mathrm{direct}}
        =
        \frac{\partial\mathbf X_{t;u}^0}
             {\partial W_{r;ij}^{0}}
        =
        \delta_{rt}
        \frac{1}{\sigma\sqrt{d^\mathrm{in}_t}}\,
        X_{t;u,i}\hat{\mathbf e}_j,
        \label{eq:proxy-prop-encoder-derivative}
    \end{equation}
    where $\hat{\mathbf e}_j$ is a unit vector. 
    Pooling over the token index in Eq.~\ref{eq:proxy-prop-loss-derivative-form} and substituting into the gradient form in Eq.~\ref{eq:proxy-prop-gradient-form}, the corresponding direct contribution to the gradient is 
    \begin{equation}
        g_{r;ij}^{0}
        \big|_{\mathrm{direct}}
        =
        \frac{\lambda_r\Delta_r}{\sigma D}
        \frac{1}{N_r}
        \sum_{u=1}^{N_r}
        \frac{1}{\sigma\sqrt{d^\mathrm{in}_r}}X_{r;u,i} 
        w_{r;j}^{L+1}
        :=
        \lambda_r\Delta_r
        \frac{1}{\sigma^2D\sqrt{d^\mathrm{in}_r}}\bar{X}_{r;i} 
        w_{r;j}^{L+1},
        \label{eq:proxy-prop-emb-grad}
    \end{equation}
    where in the last line we use the bar to indicate pooling over $N_r$ tokens. 
    Using the approximation of Adam in Eq.~\ref{eq:proxy-prop-adam-sign-approx}, the embedding weights move by an amount 
    \begin{equation}
        \delta W_{r;ij}^{0}
        \sim
        -\eta^0
        \operatorname{sign}(\Delta_r)
        \operatorname{sign}(\bar{X}_{r;i})
        \operatorname{sign}(w^{L+1}_{r;j}),
        \label{eq:proxy-prop-emb-movement}
    \end{equation}
    inducing a change in each embedding activation
    \begin{align}
        \delta X_{r;u,i}^{0}
        &=
        \frac{1}{\sigma\sqrt{d^\mathrm{in}_r}}
        \sum_{j=1}^{d^\mathrm{in}_r}
        X_{r;u,j}
        (\delta W^{0})_{r;j,i}
        \sim
        -\eta^0
        \operatorname{sign}(\Delta_r)
        \operatorname{sign}
        \big(w_{r;i}^{L+1}\big)
        \frac{1}{\sigma\sqrt{d^\mathrm{in}_r}}
        \sum_{j=1}^{d^\mathrm{in}_r}
        X_{r;u,j}
        \operatorname{sign}(\bar X_{r;j}).
        \label{eq:sn2-encoder-feature-shift}
    \end{align}
    Consequently,
    \begin{equation}
        \mathbb E\!\left[
            \big(\delta X_{r;u,i}^{0}\big)^2
        \right]
        \sim
        \frac{(\eta^0)^2}{\sigma^2 d^\mathrm{in}_r}
        \mathbb E\!\left[
            \left(
                \sum_{j=1}^{d^\mathrm{in}_r}
                X_{r;u,j}\operatorname{sign}(\bar X_{r;j})
            \right)^2
        \right]
        \sim
        \frac{(\eta^0)^2}{\sigma^2}.
        \label{eq:sn2-encoder-scale}
    \end{equation}
    The final scaling assumes that the input sum has a finite, nonvanishing scale as $D$ varies; in particular, the input features must have sufficient alignment with the signs of their pooled features. 
    Because $d^\mathrm{in}_r$ is held fixed, this gives the same width dependence for every token order. 
    Order-one encoder feature movement follows from the choice $\eta^0 = \eta_0\sigma$. 
    
    \paragraph{Residual branches.}
    Define the features mixed by the frozen-attention proxy matrices as
    \begin{equation}
        b_{rs;ui}^{\ell}
        :=
        \left(
            \mathbf T_{rs}
            \mathbf X_{s}^{\ell}
        \right)_{ui}.
        \label{eq:proxy-prop-mixed-feats}
    \end{equation}
    The direct derivatives of the final stream with respect to $W^\ell_{rs;ij}$ in each residual layer are
    \begin{equation}
        \frac{\partial\mathbf X_{t;u}^{L}}
             {\partial W_{rs;ij}^{\ell}}
        \bigg |_{\mathrm{direct}}
        =
        \frac{1}{L\sqrt{(R+1)D}}
        \delta_{tr} b^{\ell-1}_{rs;ui} \hat{\mathbf e}_j
        \label{eq:sn2-residual-derivative}
    \end{equation}
    with corresponding residual direct gradient contributions from Eqs.~\ref{eq:proxy-prop-gradient-form} and~\ref{eq:proxy-prop-loss-derivative-form},
    \begin{equation}
        g_{rs;ij}^{\ell}
        \big|_{\mathrm{direct}}
        =
        \frac{\Delta_r\lambda_r}{\sigma D}
        \frac{1}{L\sqrt{(R+1)D}}
        \bar b^{\ell-1}_{rs;i}
        w_{r;j}^{L+1}.
        \label{eq:sn2-residual-gradient}
    \end{equation}
    The sign-update Adam approximation gives
    \begin{equation}
        \delta W_{rs;ij}^{\ell}
        \sim
        -\eta^\ell \
        \text{sign}(\Delta_r)
        \text{sign}(\bar b_{rs;i}^{\ell-1})
        \text{sign}(w_{r;j}^{L+1}).
        \label{eq:sn2-residual-weight-shift}
    \end{equation}
    Suppressing higher order terms contributing products of two simultaneous changes, feature movement in the residual branch is
    \begin{align}
        \delta X_{r;u,i}^{\ell+1}
        \simeq
        \delta X_{r;u,i}^{\ell}
        +
        \frac{1}{L\sqrt{R+1}}
        \sum_{s=0}^{R}
        \bigg[
        \frac{1}{\sqrt{D}}
        \sum_{j=1}^D
        \bigg(
            \delta b^\ell_{rs;u,j} W^{\ell+1}_{rs;ji}
            +
            b^\ell_{rs;u,j} \delta W^{\ell+1}_{rs;ji}
        \bigg)
        \bigg]
        \label{eq:sn2-particle-movement}
    \end{align}
   By recursive assumption that input features remain order-one with respect to scale, the first two terms are order-one. 
   To isolate the learning-rate dependence, consider the last term,
    \begin{align}
        \delta X^{\ell+1}_{r;u,i}\big|_{\delta W}
        \sim
        -\frac{\eta^\ell \ \text{sign}(\Delta_r)\,\text{sign}(w^{L+1}_{r;i})}{L\sqrt{R+1}}
        \sum_{s=0}^R
        \frac{1}{\sqrt{D}}
        \sum_{j=1}^D
        b^\ell_{rs;u,j}
        \text{sign}(\bar b^{\ell}_{rs;j})
        \label{eq:sn2-message-weight-shift}
    \end{align}
    If the features are order one and the sum over hidden coordinates
    has a coherent, nonvanishing order-$D$ component, then
    \begin{equation}
        \mathbb E\!\left[
            \bigg(
                \delta X^{\ell+1}_{r;u,i}
                \big|_{\delta W}
            \bigg)^2
        \right]
        \sim
        \frac{(\eta^\ell)^2 D}{L^2}
        \label{eq:sn2-residual-scale}
    \end{equation}
    The prescription $\eta^\ell =\eta_0/\sqrt{D}$ keeps this contribution order $L^{-1}$, so that the $L$ residual steps add up to an order-one change.

    \paragraph{Readouts.}
    Readout gradients are 
    \begin{equation}
        g^{L+1}_{r;i}
        =
        \frac{\lambda_r\Delta_r}{\sigma D}
        \bar X^L_{r;i}
        \label{eq:sn2-decoder-gradient}
    \end{equation}
    so the sign-update approximation of Adam yields
    \begin{equation}
        \delta w_{r;i}^{L+1}
        \sim -\eta^{L+1}\ 
        \text{sign}(\Delta_r)
        \text{sign}(\bar X^L_{r;i}). 
        \label{eq:sn2-decoder-weight-shift}
    \end{equation}
    Suppressing higher order terms combining two simultaneous changes, contributions to the readout scale are of the form 
    \begin{equation}
        \delta \hat y_r = 
        \frac{1}{\sigma D}
        \sum_{j=1}^D \bigg[
            \delta \bar X^L_{r;j}w^{L+1}_{r;j}
            +
            \bar X^L_{r;j}\delta w^{L+1}_{r;j}
        \bigg] 
    \end{equation}
    The first term is order one by our recursive assumption. Holding the hidden features fixed to isolate the decoder update, its contribution to the full scalar output is
    \begin{align}
        \delta\hat y_r\big|_{\delta w}
        &=
        \frac{1}{\sigma D}
        \sum_{j=1}^D 
        \bar X^L_{r;j}
        \delta w^{L+1}_{r;j}
        \sim
        -\frac{\eta^{L+1}\ \text{sign}(\Delta_r)}{\sigma D}
        \sum_{j=1}^{D}
        \bar X^L_{r;j}
        \text{sign}(\bar X^L_{r;j})
        \label{eq:sn2-decoder-output-shift}
    \end{align}
    In this case, the output sum is coherent, so 
    \begin{align}
        \mathbb{E}[(\delta \hat y_r\big|_{\delta w})^2]
        \sim 
        \frac{(\eta^{L+1})^2}{\sigma^2},
    \end{align}
    which remains order-one with the rule $\eta^{L+1}=\eta_0\sigma$.
\end{proof}

\subsection{Un-freezing the proxy}
\label{app:attention}

The frozen-attention proxy in Def.~\ref{def:proxy} fixes row-stochastic message passing operators $\mathbf T_{rs}$ in each layer. 
We incorporate learned attention by replacing each $\mathbf T_{rs}$ in Def.~\ref{def:proxy} (P2) with masked attention over $H$ heads with width $d_h:=D/H$. 
Suppressing the layer index, each attentional update from token order $s$ to token order $r$ operates on QKV inputs
\begin{equation}
    \mathbf Q^h_r = \tfrac{1}{\sqrt D}\mathbf X_r\mathbf W^h_{Q,rs},
    \qquad
    \mathbf K^h_s = \tfrac{1}{\sqrt D}\mathbf X_s\mathbf W^h_{K,rs},
    \qquad
    \mathbf V^h_s = \tfrac{1}{\sqrt D}\mathbf X_s\mathbf W^h_{V,rs},
    \label{eq:attn-prop-qkv}
\end{equation}
aggregating over features with a learned attentional update,
\begin{equation}
\begin{aligned}
    \mathbf A^h_{rs} &= \operatorname{softmax}\!\Big(\tfrac{1}{d_h}\mathbf Q^h_r(\mathbf K^h_s)^{T} + \log\mathbf M_{rs}\Big)\\
    \mathbf B_{rs}&:=\big[\,\mathbf A^1_{rs}\mathbf V^1_s\,\big|\,\cdots\,\big|\,\mathbf A^H_{rs}\mathbf V^H_s\,\big]
\end{aligned}
    \label{eq:attn-prop-branch}
\end{equation}
where the softmax acts on rows, $\mathbf W^h_{Q,rs},\mathbf W^h_{K,rs},\mathbf W^h_{V,rs}\in\mathbb R^{D\times d_h}$ and $\mathbf W_{O,rs}\in\mathbb R^{D\times D}$ have iid $\mathcal N(0,1)$ entries, and $\mathbf B_{rs}$ is a concatenation over each attention head. 
Restoring layer indices, the residual step from Def.~\ref{def:proxy} (P2) becomes
\begin{equation}
    \mathbf X^{\ell+1}_r=\mathbf X^{\ell}_r+\frac{1}{L\sqrt{R+1}}\sum_{s=0}^R
    \frac{1}{\sqrt D}\mathbf B_{rs}^\ell \mathbf W_{O,rs}^{\ell+1}.
    \label{eq:attn-prop-residual}
\end{equation}

\begin{proposition}[Learned masked attention]\label{prop:attn-prop}
When training a model with learned attentional updates as in Eqs.~\ref{eq:attn-prop-qkv}--\ref{eq:attn-prop-residual}
under the assumptions of Proposition~\ref{prop:proxy-prop}, with $d_h$ fixed, with respect to $D$ and $L$ and for any attention supports $\mathbf M_{rs}$,
\begin{enumerate}
    \item[(i)] every $\mathbf A^h_{rs}$ is row-stochastic and supported on $\mathbf M_{rs}$;
    \item[(ii)] at initialization, the entries of $\mathbf Q_r^h$, $\mathbf K_s^h$, $\mathbf V^h_s$, and $\mathbf X_r$ are order-one, while each residual contributes at order-$L^{-1}$;
    \item[(iii)] after one optimizer step, the entries of $\mathbf V^h_s$ move by order one and those of $\mathbf Q_r^h$ and $\mathbf K_s^h$ by at most order one;
    \item[(iv)] attention-mixed features $\mathbf{A}\mathbf{V}$ remain $O(1)$ and move by at most order one if $\eta=\eta_0/\sqrt{D}$.
\end{enumerate}
Therefore, the conclusions of Proposition~\ref{prop:proxy-prop} hold: activations in the embedding and readout layers receive order-one updates, and each residual step receives an update of order $1/L$.
\end{proposition}

\begin{proof}
Suppressing layer indices, note that the proof of Prop.~\ref{prop:proxy-prop} depends on mixed features $\mathbf b_{rs}=\mathbf T_{rs}\mathbf X_s$ (see Eq.~\ref{eq:proxy-prop-mixed-feats}) in two ways: the entries of $\mathbf b_{rs}$ are order one, and their movements $\delta\mathbf b_{rs}$ scale as $\eta\sqrt D$ after one optimizer step.
The attention branch in Eq~\ref{eq:attn-prop-residual} has the form of (P2) with $\mathbf b_{rs}$ replaced by $\mathbf B_{rs}$ and $\mathbf W_{rs}$ by $\mathbf W_{O,rs}$.
It therefore suffices to show that $\mathbf B_{rs}$ has order-one entries whose movements scale as $\eta\sqrt D$.
Note that the number of heads does not affect the scaling argument, as the multiplication between $\mathbf B^\ell_{rs}$ and $\mathbf W^{\ell+1}_{O,rs}$ contracts over $D=d_h H$ dimensions.

\paragraph{(i)}
Logits masked by $M_{rs;uv}=0$ are $-\infty$, so each row of $\mathbf A^h_{rs}$ is a probability vector supported on the corresponding row of $\mathbf M_{rs}$. 
Each entry of $\mathbf A^h_{rs}\mathbf V^h_s$ is then a convex combination of entries of $\mathbf V^h_s$,
\begin{equation}
    \big|(\mathbf A^h_{rs}\mathbf V^h_s)_{u,i}\big| \le \max_{v}\big|V^h_{s;v,i}\big|.
    \label{eq:attn-prop-convex}
\end{equation}

\paragraph{(ii)}
Suppressing layer index, at input to each attentional update the entries of $\mathbf X_r$ and $\mathbf X_s$ are order one (by recursive assumption). 
The query, key, and value weights in Eq.~\ref{eq:attn-prop-qkv} are initialized iid from $\mathcal N(0,1)$ and scaled by $D^{-1/2}$, so the entries of $\mathbf Q^h_r$, $\mathbf K^h_s$ and $\mathbf V^h_s$ are order one.
Every logit in $\mathbf Q^h_r (\mathbf K_s^h)^T$ is therefore a sum of $d_h$ order-one products with random signs, so logits have size $d_h^{-1/2}$ at initialization. 
Regardless, by Eq.~\ref{eq:attn-prop-convex}, the entries of $\mathbf B_{rs}$ are order one. 
Each residual update is then
\[
  \frac{1}{N_r D}\,\mathbb{E}\Big[\big\|\mathbf X^{\ell+1}_r-\mathbf X^{\ell}_r\big\|_F^2\Big]
  = \frac{1}{L^2(R+1)}\sum_{s=0}^{R}\frac{1}{N_r D}\,
    \mathbb{E}\Big[\big\|\tfrac{1}{\sqrt D}\,\mathbf B_{rs}^\ell\mathbf W_{O,rs}^{\ell+1}\big\|_F^2\Big]
  \sim \frac{1}{L^2},
\]
where the squared sum becomes a sum over squares owing to the independence of each $\mathbf W_{O,rs}^{\ell+1}$ with respect to $s$, so residual updates contribute at order $1/L$ in each layer. 

\paragraph{(iii)}
As in Eq.~\ref{eq:sn2-residual-gradient}, we consider the direct contribution to the gradient, which reaches the readout of token order $r$ through the residual stream.
The loss depends on the output of head $h$ through
\begin{equation}
    \frac{\partial\mathcal L}{\partial(\mathbf A^h_{rs}\mathbf V^h_s)_{u,i}}
    \bigg|_{\mathrm{direct}}
    =
    C_r\,\zeta^h_{rs;i},
    \qquad
    C_r:=\frac{\lambda_r\Delta_r}{\sigma\,D\,N_r}\frac{1}{L\sqrt{R+1}},
    \qquad
    \zeta^h_{rs;i}:=\frac{1}{\sqrt{D}}
    \sum_{k=1}^{D}W^h_{O,rs;ik}\,w^{L+1}_{r;k},
    \label{eq:attn-head-signal}
\end{equation}
which is the same for every token $u$. $\zeta_{rs;i}^h$ scales like $\sigma$ because it is a sum of $D$ independent entries of size $\sigma$ normalized by $1/\sqrt{D}$.

\paragraph{Values.} For the values, the gradient is
\begin{equation}
    g^{V}_{ji}
    :=
    \frac{\partial\mathcal L}{\partial W^h_{V,rs;ji}}
    \bigg|_{\mathrm{direct}}
    =
    C_r \,\zeta^h_{rs;i}
    \frac{1}{\sqrt{D}}
    \sum_{u=1}^{N_r}\sum_{v=1}^{N_s}A^h_{rs;u,v}X_{s;v,j}
    =
    \frac{C_rN_r}{\sqrt D}\,
    \bar b^h_{rs;j}\,\zeta^h_{rs;i},
    \label{eq:attn-value-gradient}
\end{equation}
where $\bar b^h_{rs;j}=\frac{1}{N_r}\sum_u (\mathbf A^h_{rs}\mathbf X_s)_{u,j}$ is the pooled mixed feature of the proxy with $\mathbf T_{rs}=\mathbf A^h_{rs}$.
This has the form of Eq.~\ref{eq:sn2-residual-gradient}, and the sign-update Adam approximation gives
\begin{equation}
    \delta W^h_{V,rs;ji}
    \sim
    -\eta\,
    \operatorname{sign}(\Delta_r)\,
    \operatorname{sign}(\bar b^h_{rs;j})\,
    \operatorname{sign}(\zeta^h_{rs;i}).
    \label{eq:attn-value-weight-shift}
\end{equation}
The values therefore move by
\begin{equation}
    \delta V^h_{s;v,i}
    =
    \frac{1}{\sqrt D}\sum_{j=1}^{D}X_{s;v,j}\,\delta W^h_{V,rs;ji}
    \sim
    -\frac{\eta}{\sqrt D}\,
    \operatorname{sign}(\Delta_r)\,
    \operatorname{sign}(\zeta^h_{rs;i})
    \sum_{j=1}^{D}X_{s;v,j}\operatorname{sign}(\bar b^h_{rs;j})
    \sim
    \eta\sqrt D,
    \label{eq:attn-value-shift}
\end{equation}
since $\bar b^h_{rs;j}$ is an average of the rows of $\mathbf X_s$, so the sum over $j$ is coherent and grows like $D$, as in Prop.~\ref{prop:proxy-prop}.
Values thus receive order-one updates when $\eta=\eta_0/\sqrt D$.

\paragraph{Queries and keys.} Gradients for the queries and keys flow through the attention weights.
Fix a head $h$ and a pair of orders $(r,s)$, and suppress these indices.
By Eq.~\ref{eq:attn-head-signal}, the loss depends on the head output only through its component along $\boldsymbol\zeta$, so each source token $v$ enters through a single number,
\begin{equation}
    \varphi_v:=\sum_{i=1}^{d_h}\zeta_i V_{v,i},
    \qquad
    \bar\varphi_u:=\sum_{v}A_{u,v}\,\varphi_v,
    \label{eq:attn-phi}
\end{equation}
where $\bar\varphi_u$ is the attention-weighted average seen by target token $u$; to first order, the loss changes by $C_r\sum_u\delta\bar\varphi_u$.
Writing $S_{u,v}$ for the logits, so that $\mathbf A=\operatorname{softmax}(\mathbf S)$, a weighted average responds to one of its logits in proportion to the weight and to how far that entry sits from the average,
\begin{align}
    \frac{\partial\mathcal L}{\partial S_{u,v}}
    \bigg|_{\mathrm{direct}}
    &=
    \sum_{v'}
    \underbrace{\frac{\partial\mathcal L}{\partial A_{u,v'}}}_{C_r\,\varphi_{v'}}\;
    \underbrace{\frac{\partial A_{u,v'}}{\partial S_{u,v}}}_{A_{u,v'}(\delta_{v'v}-A_{u,v})}
    \nonumber\\
    &=
    C_r\Big(A_{u,v}\,\varphi_v-A_{u,v}\sum_{v'}A_{u,v'}\,\varphi_{v'}\Big)
    =
    C_r\,A_{u,v}\,\big(\varphi_v-\bar\varphi_u\big).
    \label{eq:attn-logit-gradient}
\end{align}
The gradient on a logit is therefore largest where attention is already placed and where the value's projection differs most from the row's average, and it vanishes on masked entries, where $A_{u,v}=0$.
The signals backpropagated to the queries and keys are therefore
\begin{equation}
    G^{Q}_{u,i}
    =
    \frac{C_r}{d_h}\,\kappa^{Q}_{u,i},
    \qquad
    \kappa^{Q}_{u,i}
    :=
    \sum_{v}A^h_{rs;u,v}\big(\varphi^h_v-\bar\varphi^h_u\big)K^h_{s;v,i},
    \label{eq:attn-query-signal}
\end{equation}
\begin{equation}
    G^{K}_{v,i}
    =
    \frac{C_r}{d_h}\,\kappa^{K}_{v,i},
    \qquad
    \kappa^{K}_{v,i}
    :=
    \sum_{u}A^h_{rs;u,v}\big(\varphi^h_v-\bar\varphi^h_u\big)Q^h_{r;u,i},
    \label{eq:attn-key-signal}
\end{equation}
where $\kappa^Q_{u,i}$ is the covariance, under the attention weights of row $u$, between the value projections and the $i$th key coordinate.
The query gradient is
\begin{equation}
    g^{Q}_{ji}
    :=
    \frac{\partial\mathcal L}{\partial W^h_{Q,rs;ji}}
    \bigg|_{\mathrm{direct}}
    =
    \frac{C_r}{d_h\sqrt D}
    \sum_{u=1}^{N_r}X_{r;u,j}\,\kappa^{Q}_{u,i}.
    \label{eq:attn-query-gradient}
\end{equation}
Unlike Eq.~\ref{eq:attn-value-gradient}, this does not factorize exactly, because $\kappa^Q_{u,i}$ depends on the token.
The scaling does not require it to: under the sign-update Adam approximation, $\delta W^h_{Q,rs;ji}=-\eta\operatorname{sign}(g^Q_{ji})$, so every entry of the weight update has magnitude at most $\eta$, whatever its sign pattern.

Query movement has two contributions,
\begin{equation}
    \delta Q^h_{r;u,i}
    \simeq
    \frac{1}{\sqrt D}
    \sum_{j=1}^{D}
    \Big(
        \delta X_{r;u,j}\,W^h_{Q,rs;ji}
        +
        X_{r;u,j}\,\delta W^h_{Q,rs;ji}
    \Big),
    \label{eq:attn-query-movement}
\end{equation}
where products of two simultaneous changes have been omitted at this order.
By induction over layers ($\delta\mathbf X^{\ell}=O(1)$ for every stream), the first term is at most order one.
To isolate the learning-rate dependence, consider the second term.
Since $|\delta W^h_{Q,rs;ji}|\le\eta$,
\begin{equation}
    \Big|\delta Q^h_{r;u,i}\big|_{\delta W}\Big|
    \le
    \frac{\eta}{\sqrt D}\sum_{j=1}^{D}\big|X_{r;u,j}\big|
    \sim
    \eta\sqrt D,
    \label{eq:attn-query-bound}
\end{equation}
with no assumption beyond order-one features.

The bound is reached when the features of a token are aligned with the pooled features, $X_{r;u,j}\simeq c_u\bar X_{r;j}$ with $\bar X_{r;j}:=\frac{1}{N_r}\sum_uX_{r;u,j}$.
The gradient then factorizes, $\sum_uX_{r;u,j}\,\kappa^Q_{u,i}\simeq\bar X_{r;j}\,\bar\kappa^Q_i$ with $\bar\kappa^Q_i:=\sum_uc_u\kappa^Q_{u,i}$, and the sign-update Adam approximation gives
\begin{equation}
    \delta W^h_{Q,rs;ji}
    \sim
    -\eta\,
    \operatorname{sign}(\Delta_r)\,
    \operatorname{sign}(\bar X_{r;j})\,
    \operatorname{sign}(\bar\kappa^Q_i),
    \label{eq:attn-query-weight-shift}
\end{equation}
so that
\begin{equation}
    \delta Q^h_{r;u,i}\big|_{\delta W}
    \sim
    -\eta\,
    \operatorname{sign}(\Delta_r)\,
    \operatorname{sign}(\bar\kappa^Q_i)\,
    \frac{1}{\sqrt D}
    \sum_{j=1}^{D}
    X_{r;u,j}\,\operatorname{sign}(\bar X_{r;j})
    \sim
    \eta\sqrt D.
    \label{eq:attn-query-scale}
\end{equation}
The input sum is the one that appears in the embedding layer, and the final scaling makes the same assumption: it has a finite, nonvanishing scale as $D$ varies.

The same steps apply to the keys, with $\mathbf X_s$ and $\kappa^K$ in place of $\mathbf X_r$ and $\kappa^Q$, and the values move as in Eq.~\ref{eq:attn-value-shift}, so that
\begin{equation}
    \delta V^h_{s;v,i}\sim\eta\sqrt D,
    \qquad
    \delta Q^h_{r;u,i},\ \delta K^h_{s;v,i}\lesssim\eta\sqrt D,
    \label{eq:attn-qkv-scale}
\end{equation}
with the bound on the queries and keys reached under alignment.
Order-one movement of the queries, keys, and values follows from the choice $\eta=\eta_0/\sqrt D$, which is (iii).
The queries and keys of a head receive no direct gradient when $\varphi^h_v$ is constant over a row's support, in particular when the support is a single token; their updates are then smaller. 

\paragraph{(iv)}
The logits move by
\begin{equation}
    \delta S_{u,v}
    \simeq
    \frac{1}{d_h}\sum_{i=1}^{d_h}
    \Big(\delta Q_{u,i}\,K_{v,i}+Q_{u,i}\,\delta K_{v,i}\Big)
    \lesssim
    \eta\sqrt D,
    \label{eq:attn-logit-shift}
\end{equation}
a sum of $d_h$ terms, each at most $\eta\sqrt D$ by Eq.~\ref{eq:attn-qkv-scale}, divided by $d_h$; this is where fixed $d_h$ is used.
A softmax row moves by at most twice the largest change in its logits,
\begin{equation}
    \sum_{v}\big|\delta A_{u,v}\big|
    \le
    2\max_{v}\big|\delta S_{u,v}\big|
    \lesssim
    \eta\sqrt D,
    \label{eq:attn-row-shift}
\end{equation}
and masked entries remain zero, so $\mathbf A^h_{rs}$ stays row-stochastic and supported on $\mathbf M_{rs}$.

\paragraph{Mixed features.}
The output of a head moves by
\begin{equation}
    \delta(\mathbf A\mathbf V)_{u,i}
    \simeq
    \sum_{v}\delta A_{u,v}\,V_{v,i}
    +
    \sum_{v}A_{u,v}\,\delta V_{v,i}.
    \label{eq:attn-mixed-shift}
\end{equation}
The first term is at most $\sum_v|\delta A_{u,v}|\max_v|V_{v,i}|\lesssim\eta\sqrt D$ by Eq.~\ref{eq:attn-row-shift}, and the second is a convex combination of value movements, which are of size $\eta\sqrt D$ by Eq.~\ref{eq:attn-value-shift}.
The entries of $\mathbf B_{rs}$ are therefore order one, by (ii), and move by at most $\eta\sqrt D$.

Finally, the direct gradient of the output weights is
\begin{equation}
    \frac{\partial\mathcal L}{\partial W_{O,rs;mk}}
    \bigg|_{\mathrm{direct}}
    =
    \frac{\lambda_r\Delta_r}{\sigma D}\,
    \frac{1}{L\sqrt{(R+1)D}}\,
    \bar B_{rs;m}\,w^{L+1}_{r;k},
    \qquad
    \bar B_{rs;m}:=\frac{1}{N_r}\sum_{u}B_{rs;u,m},
    \label{eq:attn-output-gradient}
\end{equation}
which is Eq.~\ref{eq:sn2-residual-gradient} with $\bar b_{rs}$ replaced by $\bar B_{rs}$.
The update of $\mathbf W_{O,rs}$, and the order-$1/L$ movement it gives each residual step, are then those of Prop.~\ref{prop:proxy-prop}, and the movement of $\mathbf B_{rs}$ contributes at most at the same order, as $\delta\mathbf b_{rs}$ does there.
The conclusions of Prop.~\ref{prop:proxy-prop} follow.

\end{proof}

\newpage 

\section{Experiments and Extended Results}
\label{app:extended}

\subsection{Standard Parameterization Baseline}
\label{sec:sp-baseline}

The standard parameterization (SP) used in Fig.~\ref{fig:transfer} is summarized in Table~\ref{tab:sp}.
The architecture is identical to the incidence transformer above, with a modified initialization and learning rate settings. 
Every weight is drawn from $\mathcal N(0, 1/\text{fan-in})$, with no corresponding forward multipliers, and every parameter is trained by Adam at a single learning rate $\eta_0$.
Residual branches are scaled by $1/\sqrt L$ and attention logits by $1/\sqrt{d_h}$.
In line with CoupledP, a factor of $1/\sqrt{R+1}$ is applied to the attention residual step, so that SP and CoupledP differ only in how they scale with $D$ and $L$. 

\begin{table}[ht!]
\caption{\textbf{Standard parameterization (SP).}
The baseline used in the learning-rate transfer comparison, with the CoupledP rule (Table~\ref{tab:coupledp}, $\sigma=D^{-1/2}$) shown for reference as (init.\ std, multiplier).
Fan-in is $d^\mathrm{in}_r$ for the embedding of token order $r$, and $D$ or $4D$ for hidden weights.
The row marked $\dagger$ is identical in the two parameterizations.}
\label{tab:sp}
\begin{center}
\begin{small}
\renewcommand{\arraystretch}{1.25}
\setlength{\tabcolsep}{6pt}
\newcommand{\nodag}{\phantom{$\dagger$}}
\begin{tabular}{@{}l c c c c@{}}
\toprule
 & \multicolumn{3}{c}{SP} & CoupledP \\
\cmidrule(lr){2-4}\cmidrule(l){5-5}
 & Init.\ std & Multiplier & Adam LR & (std, multiplier) \\
\midrule
\multicolumn{5}{@{}l}{\textit{Weights}} \\
\nodag{} Embedding & $1/\sqrt{d^\mathrm{in}_r}$ & $1$ & $\eta_0$ & $\big(D^{-1/2},\ \sqrt{D/d^\mathrm{in}_r}\big)$ \\
\nodag{} Hidden (attention, MLP) & $1/\sqrt{\text{fan-in}}$ & $1$ & $\eta_0$ & $\big(1,\ 1/\sqrt{\text{fan-in}}\big)$ \\
\nodag{} Readout & $1/\sqrt D$ & $1$ & $\eta_0$ & $\big(D^{-1/2},\ D^{-1/2}\big)$ \\
\midrule
\multicolumn{5}{@{}l}{\textit{Forward-pass scalings}} \\
\nodag{} Attention logits & -- & $1/\sqrt{d_h}$ & -- & $1/d_h$ \\
\nodag{} Attention residual & -- & $1/\sqrt{L(R+1)}$ & -- & $1/(L\sqrt{R+1})$ \\
\nodag{} MLP residual & -- & $1/\sqrt L$ & -- & $1/L$ \\
$\dagger$ Masked softmax over $\mathbf M_{rs}$ & -- & none & -- & none \\
\bottomrule
\end{tabular}
\end{small}
\end{center}
\end{table}

\subsection{Extended HyPER Dataset}
\label{sec:extended-hyper}

We created an extended version of the HyPER dataset~\cite{hyper_dataset_zenodo,birchsykes2024hyper} to enable the larger performance studies carried out in this paper. The new dataset contains roughly three times the number of training events in the original. Since the generator cards for the original benchmark were not released, we started from the publicly available MadLAD configuration for all-hadronic $t\bar t$ production~\cite{madlad}.

Events are generated at NLO in QCD with \textsc{MadGraph5\_aMC@NLO} (v2.9.16)~\cite{alwall2014madgraph}, using the NNPDF3.0 NLO parton distribution function in the five-flavor scheme via LHAPDF (v6.3.0)~\cite{buckley2015lhapdf6}. Then, the top quarks are decayed hadronically with \textsc{MadSpin} (v2.9.16)~\cite{Artoisenet:2012st}, parton shower and hadronization are performed with \textsc{Pythia}8 (v8.306)~\cite{sjostrand2015pythia}, and the detector response is simulated with \textsc{Delphes} (v3.5.0)~\cite{defavereau2014delphes}. This detector simulation uses an ATLAS-like parameterization, with jets clustered by the anti-$k_t$ algorithm at $R=0.4$~\cite{cacciari2008antikt}. The event selection and truth-labeling conventions were inferred from the released files themselves. We require at least six jets, of which at least two are $b$-tagged, and at least one $W$ boson with both decay quarks matched to jets. A quark is matched to a jet within $\Delta R < 0.4$. The ordering used to resolve cases where two quarks claim the same jet was chosen to reproduce the label pattern of the original benchmark. Events with negative generator weights are retained and treated identically to the rest, as seems to be done by the original study. 

\begin{figure*}[t]
  \centering
  \includegraphics[width=\textwidth]{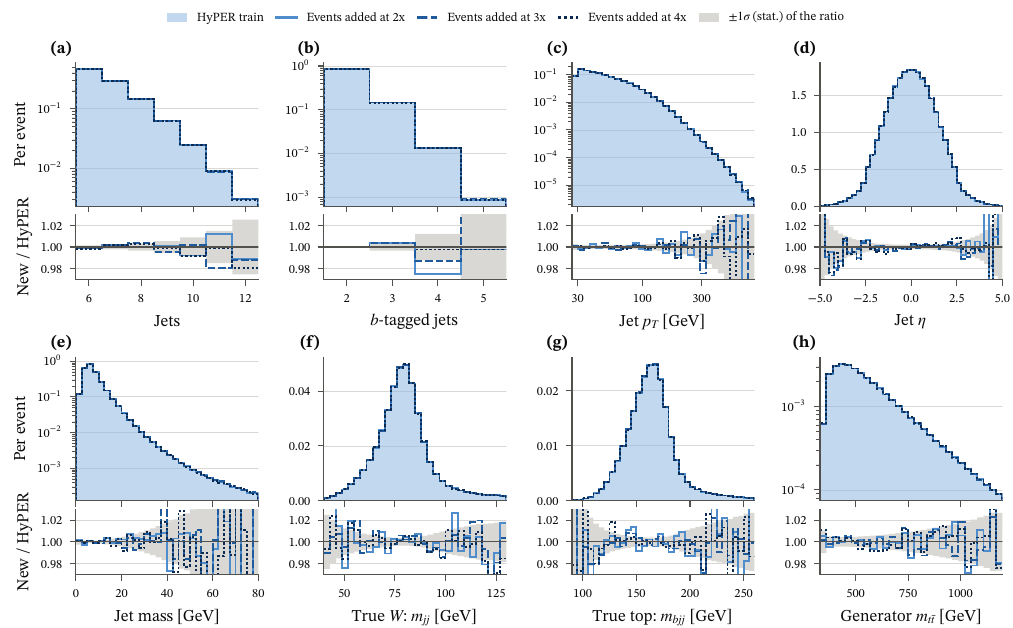}
  \caption{Comparison of the newly generated events with the original HyPER training set. The extended sample consists of the original training set plus  three times as many new events. Filled histograms show the HyPER training sample, and lines show the new events added to reach two, three and four times the original size, each normalized per event. Shown are (a) the jet multiplicity, (b) the $b$-tagged jet multiplicity, (c) the jet transverse momentum, (d) pseudorapidity and (e) mass, the invariant mass of the jets truth-matched to (f) a $W$ boson and (g) a top quark, and (h) the generator-level $t\bar{t}$ invariant mass. The lower panels show the ratio of the new events to the original, with the gray band indicating the $\pm1\sigma$ statistical uncertainty of the ratio. Since the three ratios share a denominator, the fluctuations are correlated.}
  \label{fig:extended-hyper}
\end{figure*}

We validated the correspondence between our dataset and the original in two steps. First, we compared several quantities between them, like the selection efficiency (the fraction of fully matched events in the dataset), the distributions of jet and top-quark kinematic observables (some of which are shown in Fig.~\ref{fig:extended-hyper}), the jet and $b$-tag multiplicities per event, and the truth label distributions. These all agree with the original benchmark within uncertainties. Second, we trained a classifier to separate the two samples. We found that it performs no better than chance, with or without truth labels as inputs. 

Beyond the extended size, the new dataset also stores the event weights and the generator-level decay quarks for every event, so that the truth labels can be examined or redefined as needed.

\end{document}